\documentclass[10pt,twocolumn]{article}

\usepackage[letterpaper,margin=0.75in]{geometry}
\usepackage{mathptmx}
\usepackage{courier}
\usepackage[T1]{fontenc}
\usepackage[utf8]{inputenc}
\usepackage{graphicx}
\usepackage{booktabs}
\usepackage{float}
\usepackage{array}
\usepackage{amsmath}
\usepackage{enumitem}
\usepackage{caption}
\usepackage{listings}
\usepackage[table]{xcolor}
\usepackage{microtype}
\usepackage{titlesec}
\definecolor{tabhead}{HTML}{FFFFFF}
\definecolor{tabband}{HTML}{FFFFFF}
\newcommand{\hd}[1]{\textbf{#1}}

\usepackage[most]{tcolorbox}
\tcbuselibrary{listings,skins,breakable}
\definecolor{codebg}{HTML}{F5F5F5}
\definecolor{codekey}{HTML}{000000}
\definecolor{codeval}{HTML}{000000}
\definecolor{codegray}{HTML}{8A8A8A}
\newcounter{listing}
\lstdefinestyle{marsyaml}{basicstyle=\ttfamily\footnotesize,breaklines=true,columns=fullflexible,keepspaces=true,
  emph={description,location,agents,id,spawn,initial_speed,target_speed,intent,interaction,agent,behavior,approach,lane,distance_from_intersection,map,site},
  emphstyle=\color{codekey}\bfseries,
  emph={[2]follow_trajectory,yield_to,straight,south,west,inside,outside,ego,adversary1,Town05,PRIMARY_4WAY},
  emphstyle={[2]\color{codeval}}}
\lstdefinestyle{marsscenic}{basicstyle=\ttfamily\footnotesize,breaklines=true,columns=fullflexible,keepspaces=true,
  morekeywords={following,from,for,at,with,behavior,terminate,when,after,to,seconds},
  keywordstyle=\color{codekey}\bfseries,
  emph={OrientedPoint,Car,roadDirection,distance},
  emphstyle=\color{codeval}\bfseries,
  emph={[2]YieldToEgo,FollowTrajectory},
  emphstyle={[2]\color{codeval}\itshape\bfseries}}
\lstdefinestyle{plainprompt}{basicstyle=\ttfamily\footnotesize,breaklines=true,columns=fullflexible,keepspaces=true}
\lstdefinestyle{promptsmall}{basicstyle=\ttfamily\scriptsize,breaklines=true,columns=fullflexible,keepspaces=true}

\newtcblisting{codebox}[3]{listing only,listing options={style=#1,frame=none,numbers=left,numberstyle=\tiny\color{codegray},numbersep=6pt},
  enhanced,breakable,colback=codebg,colframe=codekey,boxrule=0.5pt,arc=2pt,
  left=14pt,right=6pt,
  borderline west={2.5pt}{0pt}{codekey},
  attach boxed title to top left={yshift=-2mm,xshift=3mm},
  boxed title style={colback=codekey,arc=2pt,boxrule=0pt,top=1.5pt,bottom=1.5pt},
  fonttitle=\footnotesize\bfseries\color{white},
  title={\refstepcounter{listing}\label{#2}#3},
  before skip=1.2em,after skip=1.1em,top=2pt,bottom=2pt}
\usepackage[authoryear,round]{natbib}
\bibpunct{(}{)}{;}{a}{}{,}

\usepackage{hyperref}

\definecolor{note}{HTML}{000000}
\hypersetup{colorlinks=true, linkcolor=black, citecolor=black, urlcolor=note}
\setlist{itemsep=0.35em,topsep=0.4em}
\titleformat{\section}{\large\bfseries}{\thesection}{0.6em}{}
\titleformat{\subsection}{\normalsize\bfseries}{\thesubsection}{0.6em}{}
\titleformat{\subsubsection}{\normalsize\itshape}{\thesubsubsection}{0.6em}{}
\titlespacing*{\subsubsection}{0pt}{2ex plus 0.3ex}{0.7ex}
\titlespacing*{\section}{0pt}{3.2ex plus 0.5ex}{1.4ex}
\titlespacing*{\subsection}{0pt}{2.4ex plus 0.3ex}{0.9ex}
\begin{document}
\sloppy

% ---------------------------------------------------------------
% TITLE BLOCK
% ---------------------------------------------------------------
% {\fontsize{32}{36}\selectfont\itshape MARCS}\\[3pt]
\twocolumn[{%
{\Large MARCS: Multi-Agent Reasoning for CARLA Simulations of Autonomous Driving from the Waymo Open Motion Dataset}\\[6pt]
{\large $^1$Nitya Narahari, $^1$Prerana Somarapu, $^2$Ayush Pandey}\\[3pt]
$^1$Computer Science and Engineering, $^2$Electrical Engineering, University of California, Merced}

% ---------------------------------------------------------------
% ABSTRACT
% ---------------------------------------------------------------
\vspace{1cm}

\textit{Abstract.} Testing autonomous driving systems in simulation depends on scenarios that reflect real traffic. But writing such scenarios by hand is slow and covers only a narrow range of situations. Here, we present an end-to-end pipeline that uses Multi-Agent Reasoning for CARLA Simulations (MARCS) from the Waymo Open Motion Dataset. This pipeline converts annotated real driving scenes into Scenic programs for CARLA. We use the WOMD-Reasoning dataset that describes each scene in natural language as questions and answers. We design four LLM agents, built on GPT 6 Luna, that specify the key elements of the CARLA simulation: an environment agent, an ego vehicle agent, a surrounding vehicle agent and an interaction agent. Each agent works through a fixed YAML template, and our design ensures that the agents perform their required actions on the YAML step by step. A rule-based step then converts the completed YAML into a simulator-ready specification, and a fifth agent writes a Scenic program from this specification by calling a library of verified driving behaviors. We show the application of our pipeline in running successful CARLA simulations for several real driving scenarios in the WOMD-Reasoning dataset. We evaluate our pipeline on 46 four-way junction cases that include complex ego maneuvers such as turning left, turning right and yielding to surrounding vehicles. In 25 of the 26 cases that required a vehicle to yield, the simulation showed the correct yielding behavior. We compare the performance of MARCS with baseline zero-shot and few-shot pipelines using GPT-6.1. We find that our pipeline outperforms the baseline Scenic code generation which fails to simulate several simple scenarios. This demonstrates the utility of our multi-agent pipeline in generating verified and reliable 3D simulations of real autonomous driving scenarios.
]

% ---------------------------------------------------------------
% 1 INTRODUCTION
% ---------------------------------------------------------------
\section{Introduction}

Before an autonomous driving system reaches public roads, we want to see how it behaves in many realistic situations, and simulation is where we can do this safely. A simulator is repeatable and inexpensive, and it lets us replay a rare situation, such as two vehicles reaching an intersection at nearly the same moment, as many times as we need. The difficulty is that a test is only as good as its scenarios. A system tested on a few hand-written scenarios may fail on the traffic it later meets. As such, we need ways to build scenarios from how real drivers behave.

Real driving data gives us a starting point. The Waymo Open Motion Dataset \citep{ettinger2021womd} records how vehicles move on real roads, especially as human drivers interact with autonomous driving vehicles. Recent work added written descriptions to these recordings and released them as a new dataset called WOMD-Reasoning \citep{li2025womdreasoning}. For each recorded scene, this reasoning dataset gives a JSON file of questions and answers about the road, the ego vehicle (the vehicle that we test), the surrounding vehicles and how they interact. To run a scene in a simulator, we need to turn these sentences into a program. Scenic \citep{fremont2019scenic} is a language for writing such programs, and they can run in the CARLA simulator \citep{dosovitskiy2017carla}. Two problems stand in the way. First, a large language model (LLM) asked for a Scenic program in one step rarely gets it right: only 1\% of zero-shot and 11\% of few-shot Scenic programs were syntactically correct in earlier work \citep{elmaaroufi2024scenicnl}, and that work and others start from crash reports or text written for the purpose, not from a motion dataset \citep{zhang2024chatscene,safa2026extendedscenic}. Second, an LLM wrote the descriptions, and they leave out details that a simulator needs, such as how fast a vehicle drives or how far it is from the intersection. When we fill such a gap, we need to know that we did.

\begin{figure*}[t]
\centering
\includegraphics[width=\textwidth]{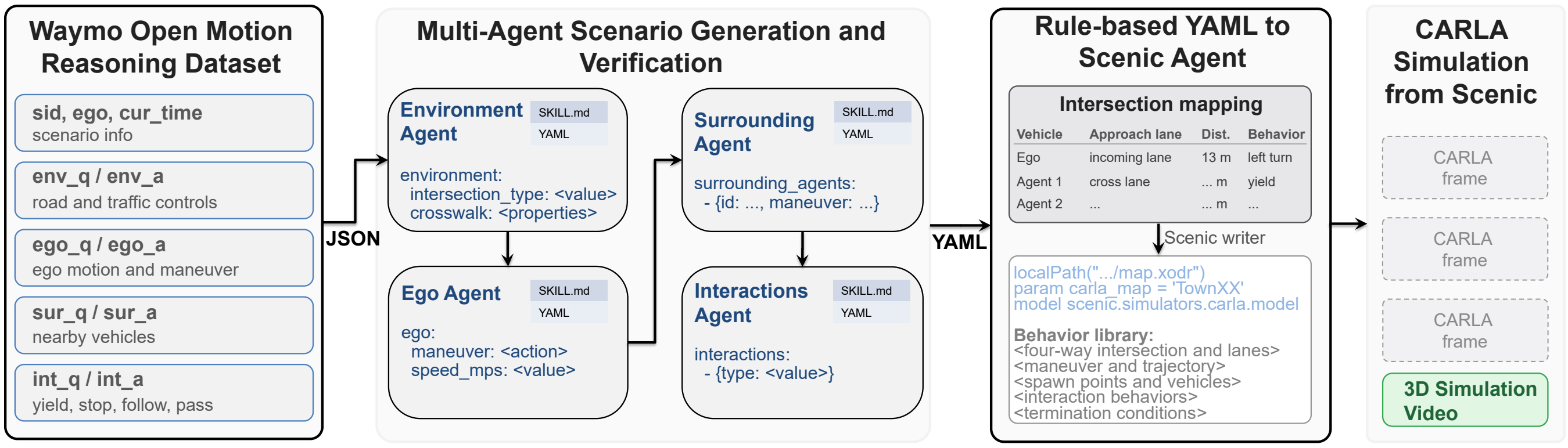}
\caption{Overview of MARCS. Four LLM agents (GPT~6 Luna) extract the facts of a WOMD-Reasoning scene into a YAML file, a rule-based step converts the YAML into a specification, and a fifth agent (GPT~6 Luna) writes the Scenic program that runs in CARLA.}
\label{fig:pipeline}
\end{figure*}

To explore this, we developed MARCS, a pipeline that turns each described scene into a Scenic program (Figure~\ref{fig:pipeline}). We separate annotation extraction, specification construction and Scenic generation. In the first step, four LLM agents read the JSON file and write what it says into a YAML file, which is a structured text file with a slot for the environment, the ego vehicle, the surrounding vehicles and their interactions. An agent leaves a slot empty when the description does not say. In the second step, a fixed set of rules turns the YAML file into a specification, which lists everything that the simulator needs, and it records each value that it had to assume. In the third step, a fifth agent writes the Scenic program from the specification, using a library of driving behaviors that we tested beforehand. This approach aims to keep each scenario faithful to the recording, so that for any scenario we can see which parts come from the data and which we assumed.

We evaluate maneuver completion, yielding and collisions in CARLA and compare MARCS with direct Scenic generation, both with and without example programs.

% FIGURE 1

% ---------------------------------------------------------------
% 2 RELATED WORK
% ---------------------------------------------------------------
\section{Related Work}

Our work is situated within the growing field of using LLMs to turn real driving data into simulated driving scenarios. Below we describe three kinds of earlier work that we build on: language added to driving data, LLMs that generate scenarios, and pipelines that split a task among several agents.

\subsection{Language Annotations for Real Driving Data}
Recordings of real traffic, such as the Waymo Open Motion Dataset \citep{ettinger2021womd}, show where each vehicle went but they do not specify why such actions were taken. In recent work \citep{sima2024drivelm}, language was added to driving data so that a computer can explain and reason about what happened. They write questions about what is on the road, what will happen next and what the car should do, and they linked the questions together so that an LLM model can answer them one after another, much as a person thinks while driving. They found that this gave a simple way to reason about a scene, and that their driving agent performed about as well as leading systems that go straight from sensors to driving. With WOMD-Reasoning \citep{li2025womdreasoning} a similar idea was applied to the WOMD data from Waymo autonomous fleet recordings. The WOMD-Reasoning dataset adds a large set of questions and answers about the map, the ego vehicle (the vehicle being studied), the other vehicles and how they interact. An LLM wrote part of these answers, and human reviewers judged most of the answers they checked to be correct. Although these datasets show that language can describe a driving scene well, they were built to study reasoning and question answering. They were not built to produce scenarios that a simulator can run.

\subsection{LLMs for Generating Driving Scenarios}
A newer line of research asks LLMs to create driving scenarios for a simulator. LCTGen \citep{tan2023lctgen} starts from a short description of traffic, such as a sentence about a busy intersection. An LLM turns the sentence into a structured plan, and a second model picks a fitting map and places the vehicles and their motion. The authors found that the scenes looked more realistic than those of earlier methods. They also noted a limit: the LLM could not place vehicles exactly, because it could not see the lane details of the map. On similar lines, ChatScene \citep{zhang2024chatscene} was developed but it creates programs directly in Scenic \citep{fremont2019scenic}, a programming language for describing driving scenarios, and these programs can run in the CARLA simulator \citep{dosovitskiy2017carla}. Here, an LLM agent first describes a dangerous situation in words, and the description is split into three parts: how the other vehicle behaves, what the road looks like and where the vehicle starts. For each part, the system looks up matching Scenic code in a database of checked examples. The authors found that these scenarios made driving systems crash more often than the scenarios from other methods. Similar to ChatScene, last year, in work called `Talk2Traffic', \citet{sheng2025talk2traffic} extend scenario generation to text, speech and sketches. They write the scene in YAML then use retrieved Scenic examples to guide code generation. So, with Talk2Traffic, a user can run the scenario and request changes in natural language. This supports interactive editing of roads, weather and vehicle behavior, while retaining a user in the refinement process. However, these approaches still work with artificial scenarios or ones that were generated by LLMs.

Several groups have worked on scenario generation from recorded traffic as well. For example, Chat2Scenario \citep{zhao2024chat2scenario} uses an LLM to interpret a description, searches a trajectory dataset for matching events and exports them as OpenSCENARIO or CarMaker files. This makes recorded events easier to retrieve for testing, although coverage depends on the events available in the dataset. \citet{miao2024dashcam} turn dashcam crash videos into Scenic programs for CARLA. They compare features of the recorded and simulated behavior and use the differences to refine the program. Their goal is to preserve the main driving behaviors while allowing changes to conditions such as weather, rather than reproducing every recorded trajectory. Further on similar lines, the work called `TrafficComposer' \citep{tu2025trafficcomposer} combines a written description with a scene image and aligns the extracted information before generating simulator scripts. The image supplies spatial details that the text can omit. The authors reported 97\% information extraction accuracy on 120 scenarios, using the two inputs together.

\subsection{Making LLM-Written Scenario Programs Reliable}
We find that, to this day, generating Scenic code from real scenarios is hard for frontier LLMs. So, several groups have proposed methods to make the generated programs more reliable. For example, ScenicNL \citep{elmaaroufi2024scenicnl} can turn real crash reports into Scenic programs. The authors found that a single prompt often does not produce valid Scenic code, so they split the job into steps. First, LLMs play the role of experts who pick out the objects and the missing details. Then the program is written in parts. Finally, the Scenic compiler and the simulator check each part and send errors back to the LLM to fix. This made the programs correct much more often. ARISE \citep{poddubnyy2026arise} builds on ChatScene and adds a repair loop: it runs each script in CARLA and gives the error messages back to the LLM, which then revises the script. The authors found that far more scripts ran without errors. \citet{safa2026extendedscenic} take a different route. They start from crash reports that include text and sketches, and they ask an LLM to write each case in an intermediate form, a YAML-based extension of Scenic (YAML is a simple structured text format) that sits between the report and the final program. A self-check then reviews the fields, and almost all of them were extracted correctly.

Structured representations also help preserve interactions before code is generated. LeGEND \citep{tang2024legend} uses one LLM to extract interaction patterns from accident reports and another to translate them into scenario templates. It then searches for concrete tests. This improves scenario diversity, although the extracted patterns use a fixed set of driving actions. SoVAR \citep{guo2024sovar} extracts accident information and solves constraints to construct vehicle trajectories on different road layouts. TARGET \citep{deng2025target} starts from traffic rules and checks a structured scenario description before generating executable tests. These methods make the required vehicle actions explicit and separate their extraction from numerical scenario construction.

So, it is clear that missing details about scenarios remain a practical challenge. Towards that end, SafeOntoGen \citep{sung2026safeontogen} worked on organizing accident records through an ontology and found missing attributes. They check whether the result fits the Korean traffic environment before generating Scenic code. Further, their validation recovered some execution failures, but other cases remained unresolved because the required road configurations were unavailable in CARLA. Thus, reliable generation depends on both extracting the description correctly and finding a simulator environment that can support it.

To address these issues, multi-agent pipelines started to take shape in 2024. With MetaGPT \citep{hong2024metagpt}, a user can give each agent a role, such as a product manager or an engineer, and then write the working procedures of human teams into the prompts. The authors observed that errors pile up when LLMs are chained together without structure. They found that giving each agent a clear role produced more coherent software than earlier chat-based multi-agent systems. ChatSim \citep{wei2024chatsim} applies this idea to driving scenes. Specialized agents handle vehicle motion, asset selection, viewpoint changes and rendering. Experiments on Waymo scenes showed that this division improved the completion of editing instructions compared with a single LLM. The system focuses on producing edited scene videos. CARLA-GS \citep{huang2026carlags} combines agents with simulator control: one agent identifies a risky interaction, another generates vehicle waypoints, and CARLA executes the motion before it is rendered in a reconstructed scene. This supports controllable corner case generation while assigning vehicle dynamics to the simulator. These applications show the value of dividing scene interpretation, motion planning and rendering among agents with defined responsibilities. We build on this work directly in our paper. Existing work has already shown how to translate crash reports, videos and user descriptions into driving simulations. But the language annotations of real motion datasets are still underexplored as sources of executable scenarios. So, in our work we design a multi-agent pipeline that preserves the maneuvers and vehicle interactions described in these real driving scenario annotations while supplying the missing details needed to run the scenario reliably.

% ---------------------------------------------------------------
% 3 THE PIPELINE
% ---------------------------------------------------------------
\section{Methodology}
\label{sec:pipeline}

\subsection{The MARCS Pipeline}
The design of MARCS is based on three key principles. Our primary goal was to (1) make every stage verifiable, so that each stage reads one file and writes another that we can verify. To achieve this, we prioritized (2) separating the JSON annotations from modeling assumptions. The agents in our pipeline leave a field empty when the annotation does not prescribe it, and we provide a fixed set of defaults that agents can use. Finally, we (3) generate Scenic programs that call a library of driving behaviors tested in CARLA. We define a behavior as a ready-made driving action, such as following a path or stopping to let another vehicle pass.

These principles address one central challenge: keeping an LLM from inventing details that the annotation does not state. The annotations are written in words, and it is important to note that an LLM produced them in the first place in the WOMD-Reasoning work. So we found that the JSON files are missing important detail such as lane information or the exact distance to the intersection. Therefore, a model asked to write a whole program from the JSON directly tends to fill each gap with plausible guesses, which can lead to incorrect simulations.

\subsubsection{Pipeline Flow}

A 3D simulation of a driving scenario is generated in MARCS through seven stages (Table~\ref{tab:stages}). Each stage reads the file that the stage before it wrote. First, ordinary code copies the facts that we can copy exactly from the JSON file into a YAML file. Next, four agents fill in this file, one part of the scene each. A rule-based step then turns the completed YAML into a specification, and a fifth agent writes the Scenic program from that specification. The five agents use GPT~6 Luna. We note that the metadata extraction and specification conversion steps in our pipeline are deterministic, which allows for reproducible simulations.

\begin{table}[H]
\centering
\small
\rowcolors{2}{white}{tabband}
\begin{tabular}{@{}>{\raggedright\arraybackslash}p{0.25\columnwidth}>{\raggedright\arraybackslash}p{0.21\columnwidth}>{\raggedright\arraybackslash}p{0.21\columnwidth}p{0.16\columnwidth}@{}}
\toprule
\rowcolor{tabhead}\hd{Stage} & \hd{Input} & \hd{Output} & \hd{LLM}\\
\midrule
Metadata extraction & WOMD-Reasoning JSON & YAML (metadata and source text) & No\\
Agent 1: environment & YAML, environment Q\&A & YAML environment section & Yes\\
Agent 2: ego vehicle & YAML, ego Q\&A & YAML ego section & Yes\\
Agent 3: surrounding vehicles & YAML, surrounding Q\&A & YAML surrounding-agent list & Yes\\
Agent 4: interactions & YAML, interaction Q\&A & YAML interactions and behaviors & Yes\\
Specification conversion & Completed YAML & Specification YAML & No\\
Agent 5: Scenic & Specification YAML & Scenic program & Yes\\
\bottomrule
\end{tabular}
\caption{The seven stages of the proposed pipeline, MARCS.}
\label{tab:stages}
\end{table}

\subsubsection{Input and YAML Template}

Each input to MARCS is one WOMD-Reasoning JSON file that describes one scene. The data come from the Waymo Open Motion Dataset, which contains 103,354 segments of 20~s of tracked objects at 10~Hz together with a map of each area. WOMD-Reasoning adds about 2.94 million question-and-answer pairs over 63 thousand of these scenes. Its authors convert the motion data into text with rules and ask GPT-4 to answer questions about it, and four people judged 91.99\% of 1,610 sampled answers to be correct \citep{li2025womdreasoning}. A file contains a scenario ID, the ID of the ego vehicle, two reference times, the IDs of related agents, and lists of paired questions and answers grouped by topic: environment, ego, surrounding vehicles and interactions. The answers are ordinary sentences, for example ``The ego agent's current speed is 8 m/s'' or ``surrounding agent 0 will yield to the ego agent because it is approaching a stop sign.'' We take everything we know about a scene from sentences like these.

We first copy the values that we can copy exactly (the IDs, the times and the original questions and answers) into a YAML file made from a fixed template. We do this in code so that facts we can copy exactly never pass through a model. The template has five parts: scenario metadata, the environment (intersection type, lanes, traffic controls and road features), the ego vehicle, a list of surrounding agents, and a list of interactions and behaviors, such as who yields to whom, who has priority, and which vehicle leads or follows. The ego vehicle and each surrounding agent record their speed, motion, maneuver, lane and position relative to the intersection. We store each position as four separate distances (front, behind, left and right) so that the direction is never ambiguous. Because every scenario has the same shape, we write each later stage once and apply it to all scenarios.

\subsubsection{Extraction Agent Design}

The central challenge in designing the agents was to make an LLM report what the annotation says and nothing more. A plain instruction such as ``extract the facts'' is insufficient, because the model tends to complete a missing detail with something plausible. Our goal was to build agents that fill a field only when the text supports it, and that leave it empty otherwise.

To achieve this, we run four agents in order, and each one is responsible for one part of the scene. Agent~1 fills the environment, Agent~2 the ego vehicle, Agent~3 the surrounding vehicles, and Agent~4 the interactions and behaviors. An agent edits only its own section of the YAML. After each agent, a validation step checks that the file is still valid YAML and that no other section changed, and it marks the scenario as failed otherwise.

Each agent follows a guide file called \texttt{SKILL.md}. It is a short plain-text document that lists the questions the agent should ask of the text, grouped by topic. For example, the file for Agent~2 asks which speed the annotation states, whether the ego vehicle is stationary, accelerating, decelerating or moving at a constant speed, which maneuver it performs, and which distances to the intersection are given. Every \texttt{SKILL.md} ends with questions about evidence and consistency, such as which attributes the text directly supports, which it leaves unspecified, and whether any answers contradict each other. These questions guide the model to separate what the annotation states from what it leaves out.

To call the model, an agent sends its \texttt{SKILL.md} and a short block of technical instructions kept in code, together with the question-and-answer pairs for its topic and the current YAML. The instructions ask for exactly one YAML document that contains the agent's own section with the template's fields, plain numbers without units, and an empty value for anything the annotation leaves unstated. The agent rejects any output that is incomplete, empty, invalid YAML, missing a field, has an extra field, or holds a list where the template expects a single value.

Agents~1 and~2 each fill a single section and need only these checks. Agents~3 and~4 handle several vehicles at once, so they follow extra rules. Several surrounding-agent fields take a fixed set of values (for example maneuver: straight, left turn, right turn or U-turn), and we reject values outside the set. The annotation refers to vehicles by number (``surrounding agent \#0''), so our code gives each entry the real vehicle ID from the list of related vehicles in the same position. It rejects an entry that maps to the ego or to an ID that is already used, and it keeps at most three surrounding agents. Agent~4 may refer only to vehicles that Agent~3 recorded, so every interaction involves a vehicle that exists in the scene.

Two details came from testing the agents. First, we noticed that directions are easy to confuse. We record ``20 meters in front of the ego agent and 10 meters on the left'' as front equal to 20 and left equal to 10, and the \texttt{SKILL.md} files require that front and behind, and left and right, stay distinct. Second, we found that a stationary vehicle may or may not yield, so the guide asks whether the annotation describes yielding explicitly. For each scenario, a verification report places the original questions and answers next to the extracted values, so that we can check each value against its source sentence by reading, without running the simulator.

\subsubsection{From YAML to a Specification}
\label{sec:spec}

The YAML describes the scene in the annotation's terms: distances beside the ego, maneuvers written as plain sentences and interaction labels. The Scenic agent needs more concrete inputs, namely a starting position on a specific road, a speed, a maneuver from a fixed list, and a behavior for each vehicle. Here a maneuver is a move such as going straight or turning left, and an approach is one of the four roads that lead into the intersection (south, east, north or west). We therefore add a deterministic step, with no LLM, that produces this specification using the constants in Table~\ref{tab:constants}. Appendix~\ref{app:defaults} explains how we chose each value and the evidence behind it.

\begin{table}[H]
\centering
\small
\rowcolors{2}{white}{tabband}
\begin{tabular}{@{}>{\raggedright\arraybackslash}p{0.3\columnwidth}>{\centering\arraybackslash}p{0.19\columnwidth}>{\raggedright\arraybackslash}p{0.4\columnwidth}@{}}
\toprule
\rowcolor{tabhead}\hd{Constant} & \hd{Value} & \hd{Use}\\
\midrule
Default speed & 8~m/s & Speed not stated\\
Default distance & 15~m & Distance to the intersection not stated\\
Minimum / maximum distance & 4~m / 45~m & Allowed starting distance from the intersection\\
Minimum gap & 8~m & Spacing between vehicles in the same approach and lane\\
Stop buffer & 2~m & Distance before the intersection at which a yielding vehicle stops\\
Queue gap & 8~m & Extra stopping distance per yielding vehicle queued ahead\\
Maximum surrounding vehicles & 3 & The nearest three are kept\\
Vehicle model & Lincoln MKZ 2017 & Used for every vehicle\\
\bottomrule
\end{tabular}
\caption{Default constants used in simulations.}
\label{tab:constants}
\end{table}

The conversion has eight steps, and for each one we explain why we made the choice.

First, we check the type of intersection. We limit MARCS to four-way intersections, so we require the environment to describe one. If the intersection type is missing, we assume a four-way intersection and log the assumption. We skip a scenario with any other type, because the lane data that we verified covers a single four-way intersection.

Second, we set up the ego vehicle. We always start the ego on the south approach heading north and place every other vehicle relative to it, because a single reference frame lets us write each later stage once and apply it to every scenario. The Scenic program places each vehicle at a single distance from the intersection along its approach lane, but the annotation gives the intersection center as two offsets from the ego, for example 20~m in front and 10~m on the left. We reduce the two offsets to one number, the straight-line distance to that point, $\sqrt{\text{forward}^2+\text{side}^2}$, where forward is front minus behind and side is right minus left. When they are missing, we fall back to the intersection-center numbers, then to a single stated distance, then to the default, in order of how directly each one measures the distance. We limit the result to between 4 and 45~m so that the start stays on the approach, and we chose these limits from the distances the annotations state (Appendix~\ref{app:defaults}). We read the maneuver from the free text and assume straight when it is missing. We place the ego in the inside lane if the annotation says second from the left and in the outside lane otherwise, and we always place a left turn in the inside lane and log the change, because in our Town05 intersection the left turn starts from the inside lane. We skip the scenario if the ego is exiting the intersection or makes a U-turn, because we do not yet support those cases (Section~\ref{sec:overall}).

Third, we set up the surrounding vehicles. We skip an entry, and log the reason, if it has no vehicle ID, is not a vehicle, is exiting, makes a U-turn, or has an approach we cannot determine, because we cannot place a vehicle without knowing which one it is and where it comes from. We choose the approach from its heading relative to the ego, then its lane relationship to the ego, then its side of the intersection, and we try the heading first because it is the most direct evidence of where the vehicle comes from. We fill lane, distance, speed (zero if stationary, default if missing) and maneuver (straight if missing) with similar rules, and we keep at most three vehicles, the nearest ones, because the scenes we selected contain between one and three surrounding agents (Section~3.2.1).

Fourth, we add spacing between vehicles and a rule for following a vehicle ahead, to prevent collisions between vehicles in the same lane. We keep vehicles in the same approach and lane at least 8~m apart. A vehicle is 4.9~m long, so 8~m leaves 3.1~m of clear space and keeps two vehicles from overlapping at the start, which Scenic would reject. We skip the scenario if no room remains within 45~m. The behavior library has no behavior for following a vehicle ahead, so a vehicle behind a stationary vehicle would drive into it. We therefore make that vehicle stationary, and we give a vehicle behind a slower vehicle that vehicle's speed. We log each change.

Fifth, we resolve the yield relations. The annotation says ``ego'' or ``surrounding agent \#2'', and the behaviors need real vehicle IDs, so we translate these words into IDs and log them. We ignore a yield, and log the reason, if either vehicle is empty or missing from the scenario, because the behavior has nothing to wait for. We also ignore a yield if the two vehicles would yield to each other, because both would wait forever.

Sixth, we number the vehicles and assign their behaviors. Scenic calls the surrounding vehicles adversaries, so we number them \texttt{adversary1}, \texttt{adversary2} and so on, in the order in which the Scenic program declares them, so that the numbers in the specification match the names in the program. A vehicle with one or more yields receives the behavior \texttt{yield\_to}, and every other vehicle receives \texttt{follow\_trajectory}, because these are the two behaviors the evaluated programs use.

Seventh, we add extra stopping room. When a yielding vehicle waits in line behind another yielding vehicle in the same lane, we give it a larger stopping distance (2~m plus 8~m for each such vehicle ahead), so that the two vehicles do not stop on the same spot.

Finally, we write the output. The specification holds the map (Town05), the intersection, the agents, the interactions, a default termination of 30~m of ego travel or 30~s, and a description of every assumption we made. We give every run an end condition so that it terminates, and we write the description so that a reader can see where the data stops and our defaults start.

The specification is a YAML file with four sections: the location (Town05 and the primary four-way intersection, with eight incoming lanes), the agents (an \texttt{ego} and \texttt{adversary1}, \texttt{adversary2} and so on, each with approach, lane, distance, speeds, intent and vehicle model), one behavior per vehicle, and termination conditions. We write every assumption into its \texttt{description}. A typical description records that the ego distance was missing and we used a default of 15~m, that the ego lane was missing and we assumed the outside lane, and that a surrounding vehicle's maneuver was missing and we assumed straight. A reader of the specification can therefore see which parts come from the data and which we filled in.

\subsubsection{Scenic Agent and Behavior Library}
\label{sec:translate}
\label{sec:behaviors}

Agent~5 is the last agent of the pipeline. It is difficult to turn the specification into a Scenic program using a fixed set of rules, because the program must choose which library behaviors to call, the path of each vehicle and where each vehicle starts for every scenario, so we develop a Scenic writer agent with its own role and prompt. The agent sends the specification to GPT~6 Luna together with a long system prompt, removes any formatting marks around the code in the response and writes a Scenic file. The prompt has four parts. The first part holds strict rules: write Scenic 2.1.0b4 code only, import the library and reuse its behaviors, use only existing roads, lanes and models, and assign the ego. The second part is reference material: the specification format, a table that maps each behavior to a library call, and the reference data for each approach. The third part is a set of fixed construction rules for trajectories, spawn points and termination. The fourth part is worked examples that cover the situations we support. A vehicle that yields to the ego also gets its own behavior that looks up the ego while the simulation runs, because the ego has not been created yet at the moment we create the other vehicle.

We wrote and tested a library of behaviors in CARLA, and we require the Scenic agent to call it. We did this because driving logic is where subtle errors occur, and a library behavior acts the same way in every scenario (Table~\ref{tab:behaviors}). The library defines six constants: a braking deceleration of 4~m/s$^2$, a default stopping distance before the intersection (the stop buffer) of 2~m, a clearance distance (the cleared margin) of 15~m that the other vehicle must travel before the waiting vehicle resumes, a resume acceleration of 2~m/s$^2$, a stop tolerance of 0.5~m, and a speed of 0.1~m/s below which a vehicle counts as stopped.

\begin{table}[H]
\centering
\small
\rowcolors{2}{white}{tabband}
\begin{tabular}{@{}>{\raggedright\arraybackslash}p{0.43\columnwidth}p{0.46\columnwidth}@{}}
\toprule
\rowcolor{tabhead}\hd{Behavior} & \hd{Purpose}\\
\midrule
\texttt{FollowTrajectory} & Drives a lane-based trajectory at a target speed, with no reaction to other vehicles\\
\texttt{YieldTo}, \texttt{YieldToEgo}, \texttt{YieldToAny} & Drives until near the intersection, stops, waits for a named vehicle (the ego, or every vehicle in a list) to pass, then resumes\\
\texttt{Brake\allowbreak WhenClose}, \texttt{Stop\allowbreak AtLocation}, \texttt{Drive\allowbreak ThenBrake} & Brakes to a stop near another vehicle, at a stop point, or after a set distance\\
\texttt{Accelerate\allowbreak WhenClose\allowbreak ToAgent}, \texttt{Accelerate\allowbreak WhenFar\allowbreak FromAgent} & Changes speed permanently when within, or beyond, a set distance of another vehicle\\
\bottomrule
\end{tabular}
\caption{Behavior library used by the Scenic writer agent.}
\label{tab:behaviors}
\end{table}

The behavior library accounts for braking distance to stop a yielding vehicle 2~m before the intersection boundary by default. The vehicle holds the stop until the vehicle it yields to has traveled more than its own distance to the intersection plus 15~m from its starting point. After that it resumes at its target speed. Two decisions shaped this behavior. First, we measure progress as the distance the other vehicle has traveled from its starting point. A test for whether the other vehicle is inside the intersection region fails for a vehicle that turns right, because such a vehicle often stays along the curb and may never be detected as inside, and the waiting vehicle would then stay stopped forever. Second, we set the cleared margin to 15~m, because a margin of 1~m let the waiting vehicle resume while the other vehicle was still halfway across in our test runs, and 15~m covers a full intersection crossing.

\subsubsection{Worked Example and Scope}

We illustrate MARCS on one scenario. The annotation says that the ego vehicle is in the intersection at 8~m/s and accelerating, that no stop signs are on its side, and that a single surrounding vehicle travels at 5~m/s, is decelerating, and will yield to the ego because it is approaching a stop sign. The agents extract these facts and record the values the annotation leaves out. The conversion step produces the specification in YAML~1: the ego starts on the south approach 15~m from the intersection (the default, since the annotation gives no distance) in an assumed lane, and the surrounding vehicle starts on the west approach 22~m away with its yield recorded as \texttt{yield\_to ego}.

\begin{codebox}{marsyaml}{lst:spec}{YAML 1: Specification for an example scenario (shortened)}
description: Auto-generated from pipeline YAML. Assumptions: ego distance
  missing: used default 15 m; ego lane missing: assumed outside; car 10
  maneuver missing: assumed straight.
location: {map: Town05, site: PRIMARY_4WAY}
agents:
- id: ego
  spawn: {approach: south, lane: outside, distance_from_intersection: 15}
  initial_speed: 8
  target_speed: 8
  intent: straight
- id: adversary1
  spawn: {approach: west, lane: inside, distance_from_intersection: 22}
  initial_speed: 5
  target_speed: 5
  intent: straight
interaction:
- {agent: ego, behavior: follow_trajectory}
- {agent: adversary1, behavior: yield_to ego}
\end{codebox}

\begin{figure*}[t]
\centering
\begin{minipage}[t]{0.24\textwidth}\centering\includegraphics[width=\linewidth]{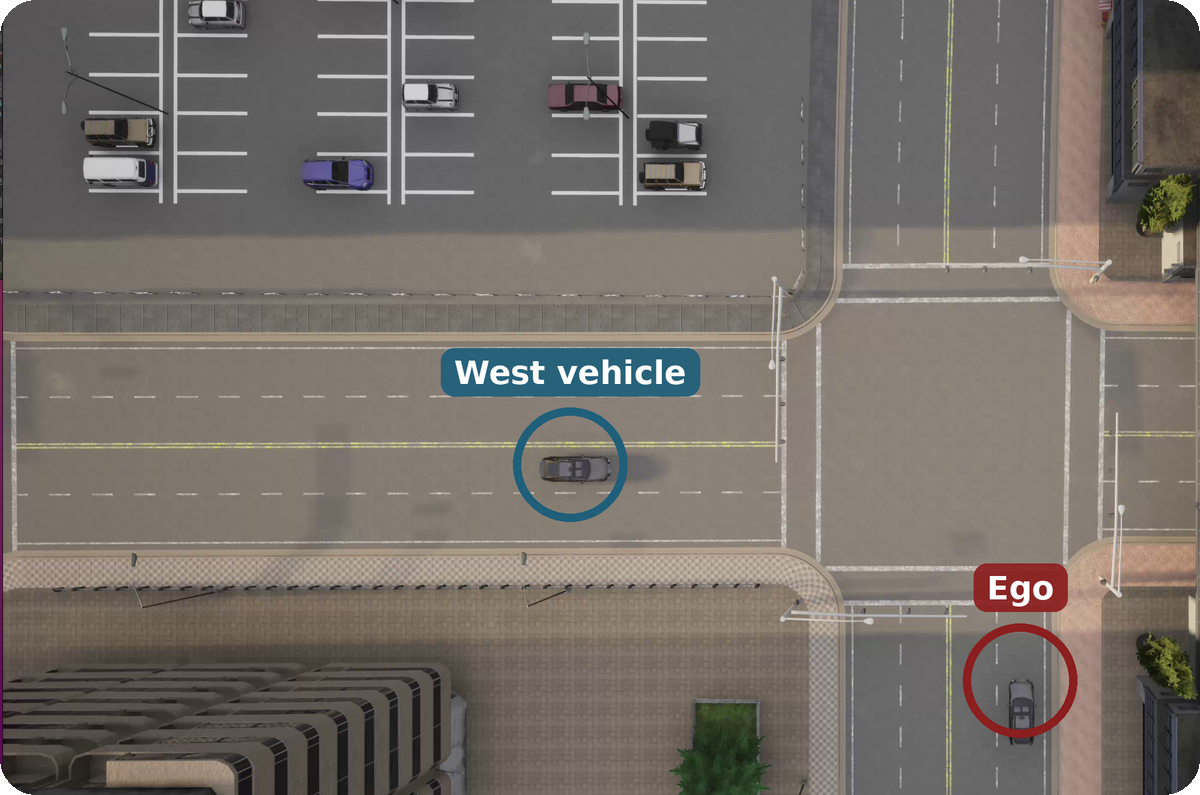}\\[0.2em]{\footnotesize (a) Ego on the south approach, other vehicle approaching from the west}\end{minipage}\hfill
\begin{minipage}[t]{0.24\textwidth}\centering\includegraphics[width=\linewidth]{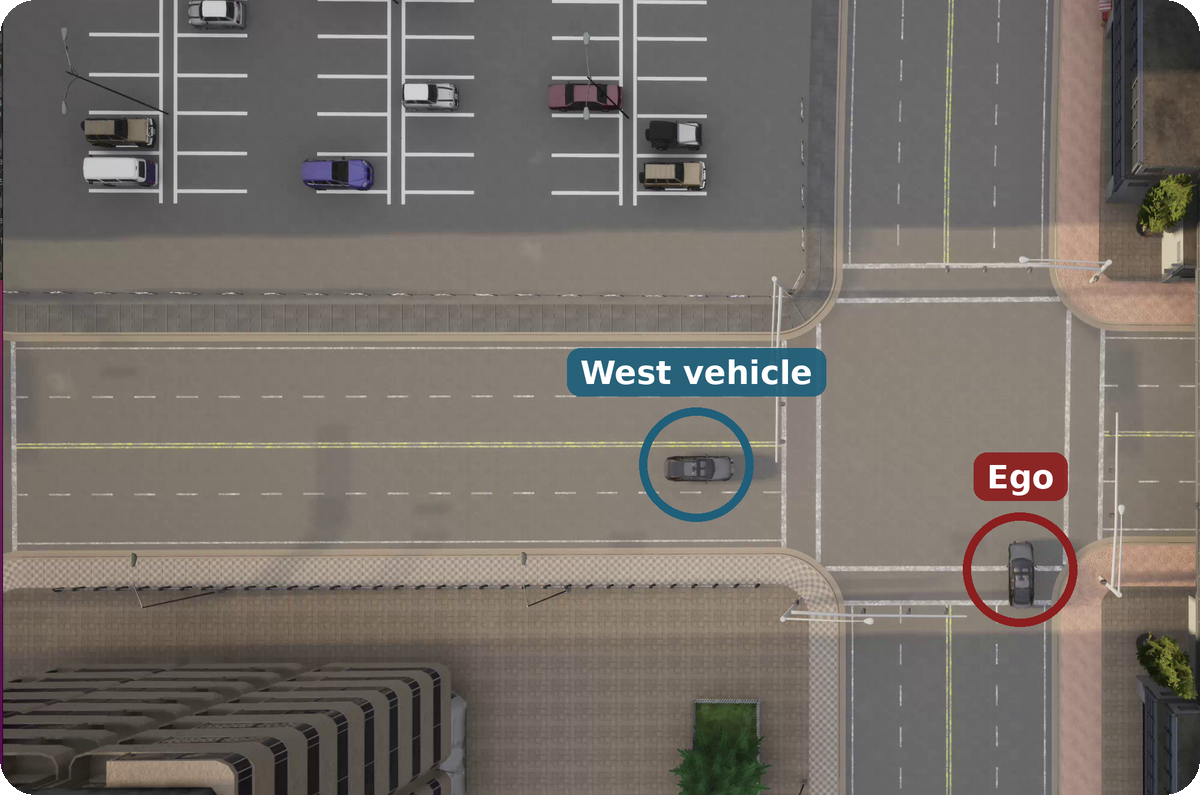}\\[0.2em]{\footnotesize (b) Ego reaches the intersection, other vehicle still approaching}\end{minipage}\hfill
\begin{minipage}[t]{0.24\textwidth}\centering\includegraphics[width=\linewidth]{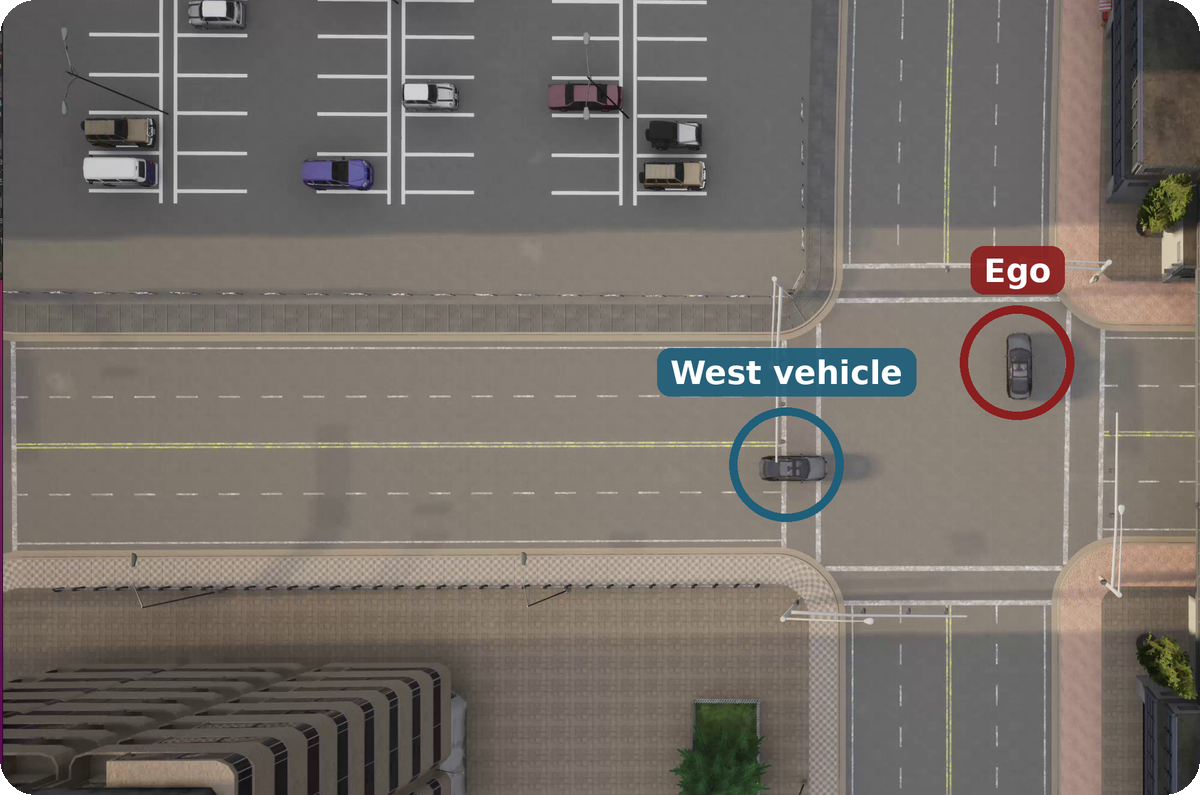}\\[0.2em]{\footnotesize (c) Ego crosses; other vehicle stops short and waits}\end{minipage}\hfill
\begin{minipage}[t]{0.24\textwidth}\centering\includegraphics[width=\linewidth]{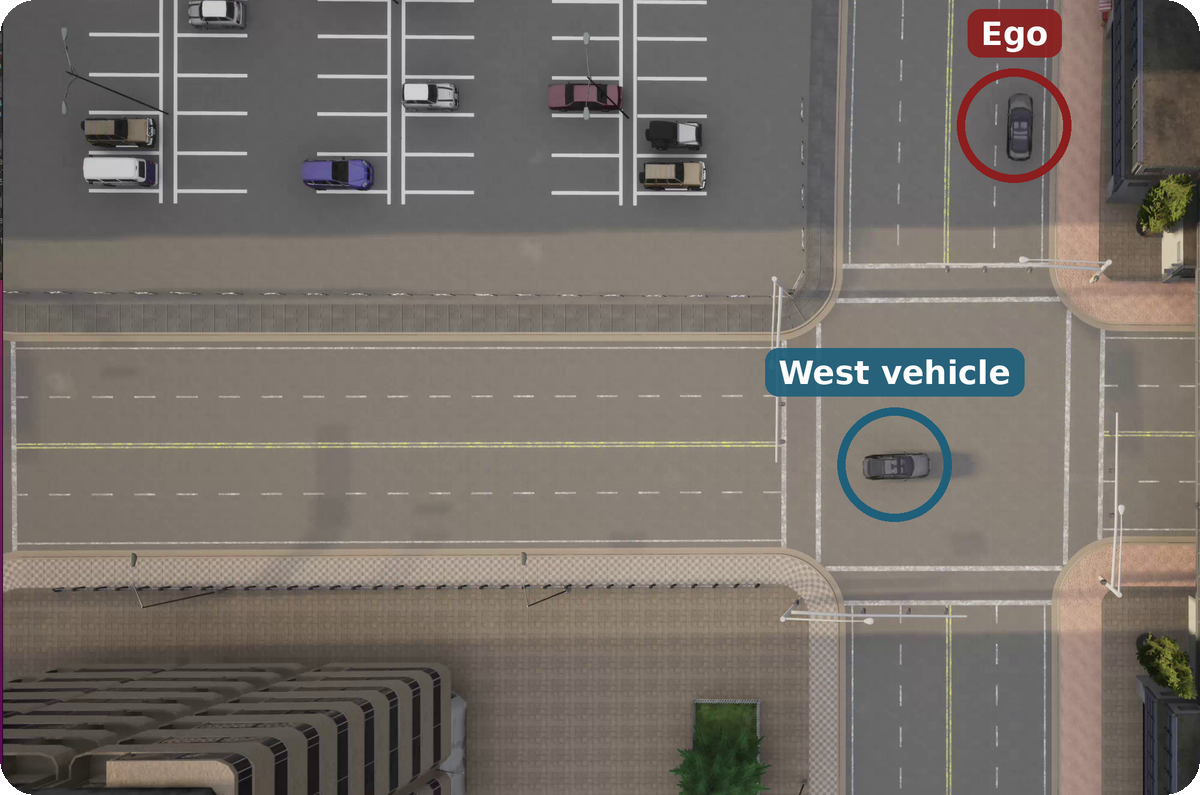}\\[0.2em]{\footnotesize (d) Ego has cleared the intersection; other vehicle resumes}\end{minipage}
\caption{Frames from the CARLA run of the example scenario (top view). The vehicle from the west yields to the ego, stops before the intersection while the ego crosses, and then resumes.}
\label{fig:example}
\end{figure*}

The Scenic agent turns this into the Scenic program in Scenic~1: the ego follows its trajectory at 8~m/s, the other vehicle uses the \texttt{YieldToEgo} behavior, and the last two lines set when the run ends. In CARLA the ego crosses the intersection while the vehicle from the west stops short of the intersection and waits until the ego has passed, which matches the annotation (Figure~\ref{fig:example}).

\begin{codebox}{marsscenic}{lst:scenic}{Scenic 1: Key lines of the generated Scenic program}
ego_spawn = OrientedPoint following roadDirection from
    ego_approach_lane.centerline[-1] for -15
adversary1_spawn = OrientedPoint following roadDirection from
    adversary1_approach_lane.centerline[-1] for -22

adversary1 = Car at adversary1_spawn,
    with behavior YieldToEgo(adversary1_trajectory, 5, ego_spawn, 15,
                             intersection)
ego = Car at ego_spawn,
    with behavior FollowTrajectory(ego_trajectory, 8)

terminate when (distance from ego to ego_spawn) > 70
terminate after 20 seconds
\end{codebox}

The scope of MARCS is limited. It handles four-way intersections with one to three surrounding vehicles. Intersections contain the interactions (yielding, crossing, turning) that make a scenario interesting and stay small enough for us to specify and verify precisely. We leave traffic lights, crosswalks, U-turns and vehicles already leaving the intersection outside the current scope. We still process annotations that mention traffic lights, crosswalks or speed bumps, but the specification has no fields for them and they do not appear in the Scenic program.

% FIGURE 2

% ---------------------------------------------------------------
% 4 EXPERIMENTAL SETUP
% ---------------------------------------------------------------
\subsection{Evaluation Setup}

A program can be valid Scenic and still produce the wrong driving, so we evaluate MARCS by running the programs that it generates in CARLA and measuring every run with an automated script. To test whether the intermediate stages of MARCS are needed, we also compare it with two baselines in which an LLM writes the Scenic program directly from the JSON file.

\subsubsection{Scenario Selection}

A pipeline that works only on easy scenes has limited use, so we wanted a set of scenarios with a range of maneuvers, speeds and numbers of vehicles. We use a local copy of WOMD-Reasoning that contains 51,854 scenario files. MARCS handles four-way intersections with one to three surrounding vehicles (Section~\ref{sec:spec}), so we counted the surrounding agents that each scenario refers to and identified 5,246 scenarios that fit this scope. We selected 50 of these as our development and evaluation set, a number small enough for us to review every run against its specification, and ran all 50 through MARCS.

\subsubsection{Simulation Setup}

We run every scenario in CARLA 0.9.13 on the Town05 map through Scenic, because Scenic provides an interface to CARLA and Town05 contains the four-way intersection that our lane data covers. We use one vehicle model (a Lincoln MKZ 2017) for all vehicles, so that any difference between runs comes from the program and not from the vehicle. We use a fixed simulator time step of 0.02~s, so that runs are comparable and a brief overlap between two vehicles is not missed. We run all five agents with the same model, GPT~6 Luna. The Scenic agent produces the Scenic programs, and we edit them only to set their termination lines to the evaluation window described below, so that every run is cut off by the same rule.

\subsubsection{Procedure}

We follow the same procedure for every scenario, so that the scenarios are treated alike. The flow for each scenario is as follows:
\begin{enumerate}
\item \textbf{Generation:} We run MARCS to produce the YAML, the verification report, the specification and the Scenic program.
\item \textbf{Simulation:} We run the Scenic program in CARLA and end the run when the ego vehicle has moved more than 70~m from its starting point or after 20~s, whichever comes first.
\item \textbf{Logging:} We log the position, heading and speed of every vehicle at every time step, so that we can compute every metric afterwards from the same record.
\item \textbf{Measurement:} We compute the metrics below from the log with an automated script.
\end{enumerate}
We run the simulator in batches of at most nine scenarios and restart it between batches, because it stops responding after about twenty consecutive runs. We repeat any run that fails because of a simulator time-out, because such a failure comes from the simulator and not from the program.

\subsubsection{Measurement Script}

We measure every run with a script so that all scenarios, and both baselines, are scored the same way. For every run, the script loads the Scenic program, runs it in CARLA with a time step of 0.02~s (at most 6,000 steps), and records the position, heading and speed of every vehicle at every step. It writes one row per run to a results table. The row contains whether the run completed (or the error), the simulated duration, the distance the ego drove, whether a collision occurred and with which vehicle, the smallest edge-to-edge gap, whether any two surrounding vehicles overlapped, the ego's expected and measured heading change and whether it completed the maneuver, and, for each surrounding vehicle, whether the program makes it yield, its peak speed, its lowest speed after that peak and whether it slowed enough. Our pipeline reads the ego maneuver and the list of yielding vehicles from the Scenic program. Due to this, we are also able to repeat a scenario several times and record a run from a chase, driver, or top-down camera in CARLA. We use the top-down recording to review each scenario visually against its specification, so that we can confirm that the automated metrics match what a person sees.

\subsubsection{Metrics}

We measure three outcomes (one for each property of an ideal scenario): the cars should not crash, the ego vehicle should do what the description says, and the cars that are supposed to give way should do so. We measure the rates of each during every CARLA run.

\begin{enumerate}
\item \textbf{Collision:} We ask whether the ego vehicle hit any other car. At every moment of the run, we draw each car as a box of its real size (4.9~m long and 1.9~m wide) and check whether the ego's box overlaps another car's box. Even a light touch counts as a collision. We use this strict rule so that no contact is missed. The script also records how close the ego came to the nearest car.
\item \textbf{Ego maneuver:} Each scenario says whether the ego should go straight, turn left, or turn right. We ask whether the ego did that. We compare the direction the ego faced at the start with the direction it faced at the end. Going straight means the direction stays about the same, a left turn means it changes by about 90 degrees to the left, and a right turn means about 90 degrees to the right. We count it as correct if the result is within 30 degrees of what was expected. We allow some room because roads curve slightly, but 30 degrees is still small enough to tell a turn from driving straight.
\item \textbf{Yielding:} A car that yields should slow down to let another car go first. For every car that the Scenic program tells to yield, we ask whether it actually slowed down. We compare its fastest speed with its slowest speed afterward, and measure it as ``yield by $X$ speed'', where $X$ is the speed reduction fraction. We require that $X$ is at least half for successful yield. Further, we do not compute yielding behavior for vehicles that never moved faster than 1~m/s.
\end{enumerate}

\subsubsection{Evaluation Window}

Each recorded Waymo clip lasts about 9~s, so the interaction at the intersection takes place in the early part of a run, and what a vehicle does long after the interaction is not part of the scenario. We therefore define the \emph{intersection window} as the first 70~m of ego travel or the first 20~s, whichever ends first, and we report our main results within it. We also report results under a longer window (150~m or 40~s), so that a reader can see the effect of this choice. We set the intersection window after a first evaluation with the longer window, and Section~4 reports both.

\subsubsection{Baselines: Zero-Shot and Few-Shot LLM}
\label{sec:baseline}

The simplest way to produce a Scenic program from a scene is to ask an LLM for it directly, so we use this as a baseline to test whether the intermediate stages of MARCS are needed. We give an LLM the same scenario files with a single prompt and ask it for a Scenic program (Appendix~\ref{app:prompt} reproduces the prompt). The model receives the map name, the simulator version, the vehicle model (called a blueprint in CARLA) and the JSON file for each scenario. It receives no lane structure of the map and no behavior library, because these are the things that MARCS adds, and we want to see what the model does without them. We give each prompt to GPT-6.1 and save the program it returns. We call this condition Baseline~A (zero-shot) and run it on all 50 selected scenarios, so that it faces the same scenes as MARCS.

We run the generated files with the same measurement script and time step as MARCS, so that the scores are comparable, and we use a cap of 40~s so that the programs are not cut off before they finish. Because the generated files use Scenic 3 syntax (\texttt{new Car}, specifiers on separate lines) even though the prompt names the version, we apply mechanical syntax repairs (removing \texttt{new}, adding commas between specifiers, reducing three-dimensional vectors to two dimensions, and renaming \texttt{agent\_N} to \texttt{adversaryN}). We make these repairs so that a syntax error does not hide other failures, and we leave every position, speed and heading unchanged, so that the repairs do not change the scenario. If Scenic still rejects a file because the generated vehicles overlap or lie off the road, we count it as a failure to produce a scene, because such a file cannot be simulated.

We also test Baseline~B (few-shot). To give the model a fair chance, we repeat the experiment with four correct example programs in the system prompt (Appendix~\ref{app:prompt}). Each example pairs a short description of a scene with a Scenic program that loads and runs in CARLA: an ego driving straight alone, an ego yielding to a vehicle from the right, an ego braking for an oncoming vehicle that turns left, and an ego turning right alone. We take the examples from the example set of the MARCS Scenic agent, so that the model sees how a working program is built, and none of them is one of the 50 evaluation scenarios, so that the model never sees a scenario it is tested on. The programs call the same behavior library and look up lanes in the same way as MARCS programs. The model, its settings, the 50 scenarios, the 40~s cap and the measurement script are the same as for Baseline~A, and the model again reads the raw JSON. We run the generated files without any repair, so that any failure comes from the model's output and not from our edits.

% ---------------------------------------------------------------
% 5 RESULTS
% ---------------------------------------------------------------
\section{Results}

Our methodology allowed us to evaluate MARCS on three outcomes: collisions, completed maneuvers and yielding. We first report these outcomes for MARCS, then show how the choice of evaluation window changes them, and finally compare MARCS with the two baselines. Figure~\ref{fig:baseline-flow} gives a first picture of the comparison on one scenario, in which the zero-shot baseline ignores the left turn and the yield and MARCS produces both.

\subsection{Overall Outcomes}
\label{sec:overall}

Of the 50 selected scenarios, 46 produced a specification, and we evaluate those 46. The conversion step skipped the other four as unsupported: in two the ego vehicle is already leaving the intersection at the start of the scene, and in two it makes a U-turn (Table~\ref{tab:funnel}).

\begin{table}[H]
\centering
\small
\rowcolors{2}{white}{tabband}
\begin{tabular}{@{}>{\raggedright\arraybackslash}p{0.74\columnwidth}r@{}}
\toprule
\rowcolor{tabhead}\hd{Stage} & \hd{Scenarios}\\
\midrule
WOMD-Reasoning files in the local copy & 51,854\\
Four-way intersections with 1--3 surrounding agents & 5,246\\
Selected for development and evaluation & 50\\
Skipped as unsupported (ego exiting: 2; ego U-turn: 2) & 4\\
Converted to a specification, translated and simulated & 46\\
\bottomrule
\end{tabular}
\caption{From the full dataset to the 46 evaluated scenarios.}
\label{tab:funnel}
\end{table}

The 46 scenarios cover a range of situations. The ego vehicle goes straight in 19 scenarios, turns left in 14 and turns right in 13, with initial speeds between 3 and 20~m/s. The scenarios contain 70 surrounding vehicles in total: 6 scenarios have none, 20 have one, 10 have two and 10 have three. The surrounding vehicles start on all four approaches (south: 24, east: 19, north: 15, west: 12). Of the 46 scenarios, 35 contain at least one yield behavior, and in almost all of these a surrounding vehicle yields to the ego. The 46 generated programs use only the \texttt{FollowTrajectory} behavior and the yield behaviors.

We ran all 46 scenarios to completion (Table~\ref{tab:results}).

\begin{table}[H]
\centering
\rowcolors{2}{white}{tabband}
\begin{tabular}{lcc}
\toprule
\rowcolor{tabhead}\hd{Metric} & \hd{Count} & \hd{Rate}\\
\midrule
Scenarios completed & 46 / 46 & 100\%\\
Collisions in the intersection window & 0 / 46 & 0\%\\
Ego completed specified maneuver & 45 / 46 & 97.8\%\\
Yielding vehicles slowed & 25 / 26 & 96.2\%\\
\bottomrule
\end{tabular}
\caption{Results for the 46 scenarios in CARLA 0.9.13 (Town05) within the 70~m / 20~s intersection window.}
\label{tab:results}
\end{table}

\textbf{Collisions:} Within the intersection window, none of the 46 scenarios had a collision.

\textbf{Ego Maneuver:} The ego vehicle completed its specified maneuver in 45 of the 46 scenarios (97.8\%).

\textbf{Yielding:} We evaluated 26 yielding events, and the vehicles that were meant to yield slowed by at least half in 25 of them (96.2\%).

\subsection{Effect of the Evaluation Window}
\label{sec:window}

Two scenarios were fully correct only under the longer window. In the first, the ego makes a turn but first waits at the intersection for a slow oncoming vehicle. In the 20~s window it moved only 14.1~m and its heading had not changed, so we did not count the maneuver as completed. This matches the annotation, since the ego yields, and the wait simply takes longer than the window allows. Under the longer window the ego completed the turn. In the second scenario, one of two yielding vehicles did not slow by 50\% within the shorter window even though the ego completed its turn (a $90^{\circ}$ turn over 87.3~m), and under the longer window both slowed.

Table~\ref{tab:window} compares the two windows. The longer window records two outcomes that the intersection window misses, and it also shows two collisions that the intersection window does not.

\begin{table}[H]
\centering
\small\setlength{\tabcolsep}{4pt}
\rowcolors{2}{white}{tabband}
\begin{tabular}{lcccc}
\toprule
\rowcolor{tabhead}\hd{Window} & \hd{Ran} & \hd{Collisions} & \hd{Maneuver} & \hd{Yields}\\
\midrule
70 m / 20 s & 46 / 46 & 0 / 46 & 45 / 46 & 25 / 26\\
150 m / 40 s & 46 / 46 & 2 / 46 & 46 / 46 & 26 / 26\\
\bottomrule
\end{tabular}
\caption{Results under the two evaluation windows. The long-window results combine one full run and a rerun of four scenarios that had been interrupted by simulator time-outs.}
\label{tab:window}
\end{table}

In one of the two long-window collisions, the ego travels straight at 20~m/s with a follower in the same lane about 8~m behind, and the first overlap occurs at roughly 24~s, with the vehicle centers 4.9~m apart, which is exactly one vehicle length. The two vehicles end up nose to tail, long after the interaction at the intersection and well beyond the roughly 9~s that the recorded clip covers. We suspect that this collision comes from vehicles that keep driving in the same lane after the interaction has ended. We found no overlap within the intersection window in either scenario, so we report collisions within that window and show both windows in Table~\ref{tab:window}.

\subsection{Comparison With the Baselines}

\begin{figure*}[!t]
\centering
\includegraphics[width=\textwidth]{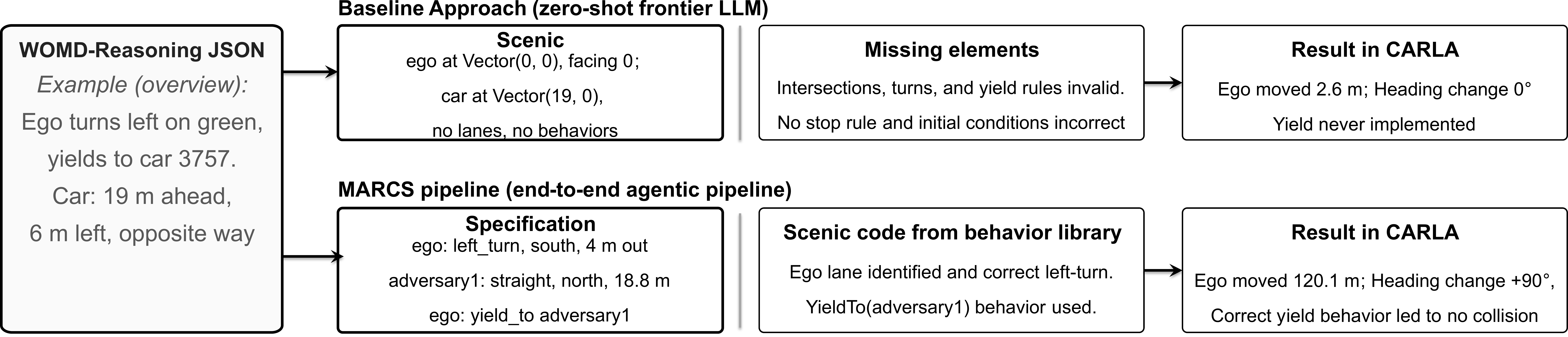}
\caption{The left-turn scenario through the zero-shot baseline (top) and through MARCS (bottom). The baseline ignores the left turn and the yield; MARCS produces both.}
\label{fig:baseline-flow}
\end{figure*}

\begin{figure*}[!t]
\centering
\begin{minipage}[c]{0.50\textwidth}
\tcbset{colback=white,colbacktitle=codebg,coltitle=black,colframe=black,
boxrule=0.4pt,arc=0pt,left=4pt,right=4pt,top=2pt,bottom=2pt,
toptitle=2pt,bottomtitle=2pt,fonttitle=\bfseries\footnotesize,
fontupper=\footnotesize,before skip=0pt,after skip=4pt}
\begin{tcolorbox}[title=Scenario metadata]
\texttt{"sid": "1e066d1c7bb80349", "ego": 8641}\\
\texttt{"cur\_time": 1.0, "future\_time": 3.0}\\
\texttt{"rel\_id": [3757, 8641]}\\
\texttt{"rel\_qa\_id": [0, 1]}
\end{tcolorbox}
\begin{tcolorbox}[title=Environment]
\texttt{"env\_q": [...], "env\_a": [...]}\\
Intersection, traffic controls and road features
\end{tcolorbox}
\begin{tcolorbox}[title=Ego vehicle]
\texttt{"ego\_q": [...], "ego\_a": [...]}\\
Speed, motion, position and maneuver
\end{tcolorbox}
\begin{tcolorbox}[title=Surrounding vehicles]
\texttt{"sur\_q": [...], "sur\_a": [...]}\\
Vehicle type, speed, position and heading
\end{tcolorbox}
\begin{tcolorbox}[title=Interactions]
\texttt{"int\_q": [...], "int\_a": [...]}\\
Yield relations and intended actions
\end{tcolorbox}
\end{minipage}\hfill
\begin{minipage}[c]{0.48\textwidth}
\centering
\includegraphics[width=\linewidth]{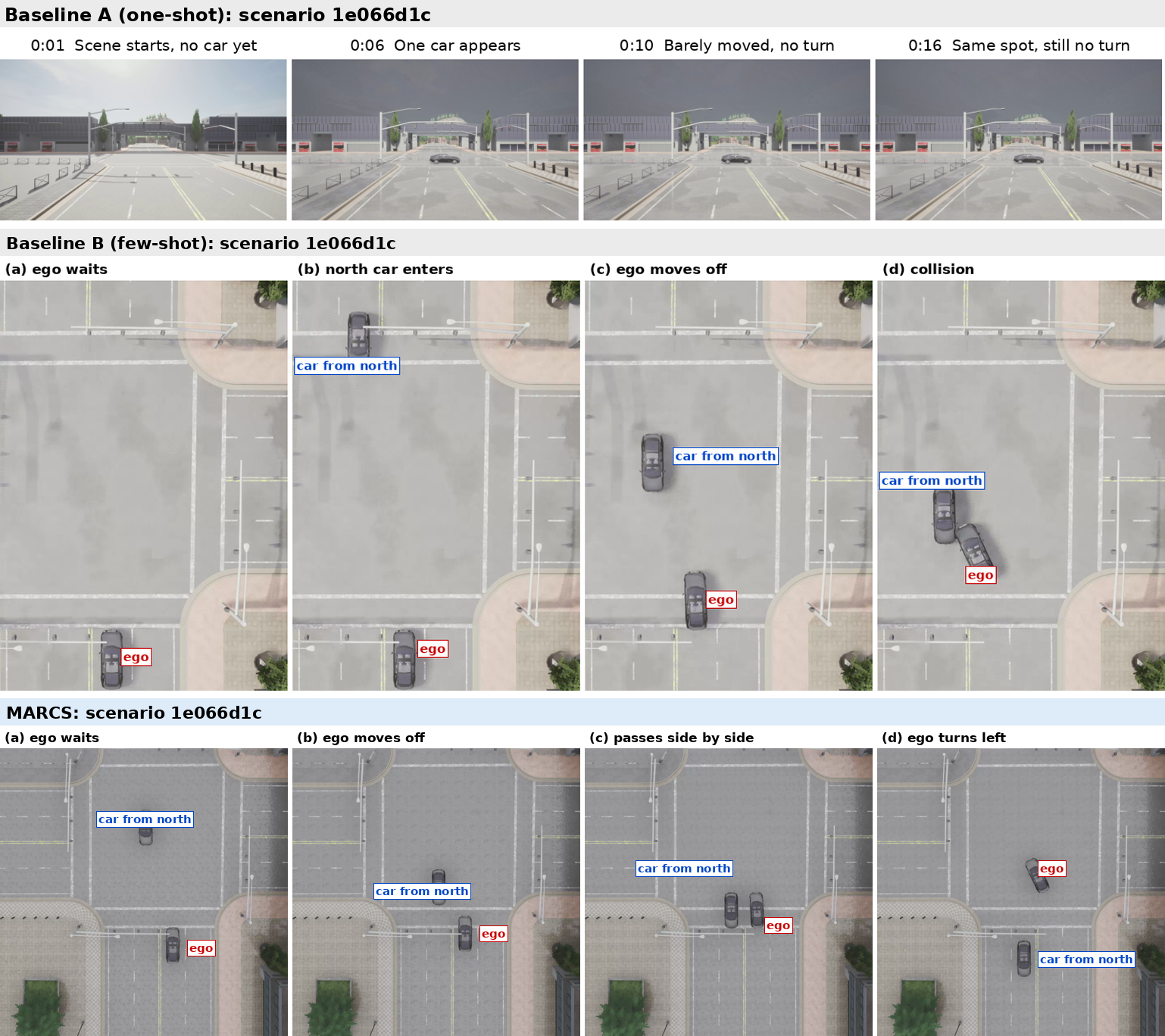}
\end{minipage}
\caption{An example left-turn scenario. Left: JSON annotation blocks (full JSON in Appendix~\ref{app:scenario-json}). Right, top to bottom: CARLA frames from Baseline~A, Baseline~B, and MARCS.}
\label{fig:baseline-frames}
\end{figure*}

\label{sec:baseline-results}

\textbf{Baseline~A (zero-shot):} None of the 50 Baseline~A files ran as written. After we fixed their syntax errors, Scenic rejected 26 of them (15 because vehicles overlapped and 11 because a vehicle was off the road), and the other 24 ran in CARLA (Table~\ref{tab:baseline}). Nineteen of the scenarios call for a turn (8 left, 10 right, and 1 U-turn), and none of the egos turned to within 30 degrees of the expected direction. The five straight scenarios count as correct under the heading check because the ego barely moved. The ego traveled a median of 5.2~m (between 1.3 and 10.8~m), and no vehicle yielded in any file. This baseline simulation does not have any collisions because the vehicles moved only short distances before stopping.

\textbf{Baseline~B (few-shot):} Baseline~B does better where it runs. Scenic accepts 23 of the 50 files without repair and rejects 27: 13 because vehicles overlap and 14 because a right-turning ego is placed in a lane that has no right-turn maneuver, so the program finds no path to follow. All 14 right-turn scenarios fail this way. In every file the model put the ego on the inside lane, which allows left turns and straight driving, even though Example~4 places the right-turning ego in the outside lane. We hypothesize that the model copied the lane choice of Examples~1 to~3, which all use the inside lane, and did not carry over the one example that uses the outside lane. Of the 23 runs, 21 complete the intended maneuver, including 8 of the 9 left turns and 13 of the 14 straight scenarios, and the ego travels a median of 50.1~m (range 12.3 to 64.5~m). Only four Baseline~B files contain a yield, all by the ego, and two of those four are right-turn files that fail to load; in the two that run, the ego slows for the other vehicle. The runs are not safe, however: 6 of the 23 contain a collision, 4 of them in scenarios where the ego performed the correct maneuver, and no crossing vehicle yields to the ego in any file.

\begin{table}[!tb]
\centering
\footnotesize
\setlength{\tabcolsep}{3pt}
\rowcolors{2}{white}{tabband}
\begin{tabular}{@{}>{\raggedright\arraybackslash}p{0.22\columnwidth}>{\raggedright\arraybackslash}p{0.21\columnwidth}>{\raggedright\arraybackslash}p{0.22\columnwidth}>{\raggedright\arraybackslash}p{0.25\columnwidth}@{}}
\toprule
\rowcolor{tabhead}\hd{Measure} & \hd{Baseline A (zero-shot)} & \hd{Baseline B (few-shot)} & \hd{MARCS (46 scenarios)}\\
\midrule
Accepted by Scenic without repair & 0 / 50 & 23 / 50 & --\\
Rejected by Scenic & 26 & 27 & 0\\
Runs in CARLA & 24 / 50 & 23 / 50 & 46 / 46\\
Ego completes intended maneuver & 0 / 19 turning scenarios & 21 / 23 runs (8 / 9 turns) & 45 / 46 (46 / 46 long window)\\
Median distance driven by the ego & 5.2~m & 50.1~m & 135.8~m\\
Yields observed & 0 & 2 / 2 that run & 25 / 26 (26 / 26 long window)\\
Collisions & N/A & 6 / 23 runs & 0 / 46 in intersection window; 2 / 46 long window\\
\bottomrule
\end{tabular}
\caption{Both baselines compared with MARCS. MARCS maneuver, yield and collision rows use the intersection window, with the long window in parentheses. The MARCS ego distance is over the full long-window run. The baseline ego distances are over each file's own run. Baseline~B collisions are counted over the whole run.}
\label{tab:baseline}
\end{table}

\textbf{Example: a left turn.} In the scenario of Figure~\ref{fig:baseline-flow}, the ego turns left at 6~m/s and yields to an oncoming vehicle 19~m ahead and 6~m to the left. The zero-shot baseline wrote both vehicles at fixed coordinates, (0, 0) and (19, 0), with no lane, no turn and no yield, and the ego moved 2.6~m with no change in heading. MARCS produced a specification with a left-turn ego on the south approach yielding to the oncoming vehicle. In CARLA, the ego waited for the oncoming vehicle to pass, turned left and left the intersection, moving 120.1~m with a $+90^{\circ}$ heading change (Figure~\ref{fig:baseline-frames}). We also compared the Baseline~B and MARCS programs for this scenario line by line. Both place the ego on the south approach and the other vehicle on the north approach, with matching speeds, and both call a yield behavior. They differ in one argument: the yield behavior needs the other vehicle's distance to the intersection. MARCS passes 18.8~m, which the rule-based step computes. Baseline~B passes the vehicle's target speed of 6 in that position, so the ego treats the other vehicle as 6~m from the intersection and moves off while it is still crossing, and the two vehicles collide (Figure~\ref{fig:baseline-frames}, middle row). A single misplaced argument is enough to turn a program that looks correct into a collision, and the program gives no sign of the mistake.

\begin{figure*}[!t]
\centering
\includegraphics[width=\textwidth]{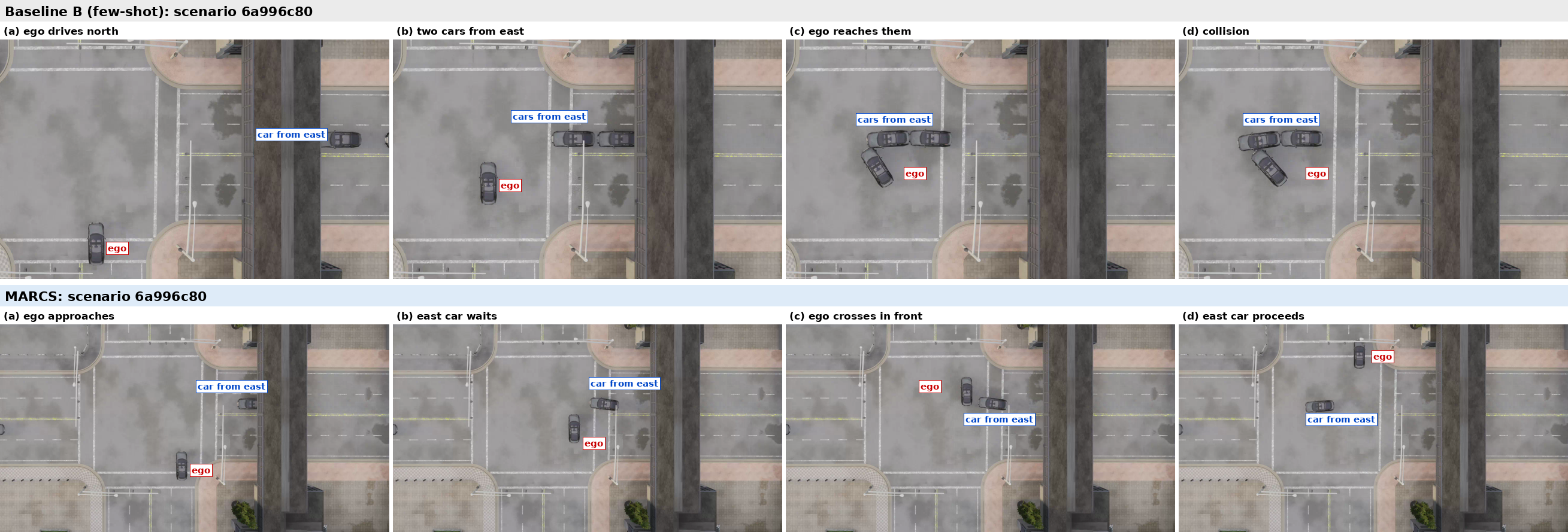}
\caption{The straight-drive scenario (ego drives straight and three vehicles yield to it), top view. Top: Baseline~B, where no vehicle yields and the ego collides with two vehicles from the east. Bottom: MARCS, where the east vehicle waits for the ego to cross.}
\label{fig:cmp-6a99}
\end{figure*}

\textbf{Example: a straight drive.} Here the ego drives straight at 4~m/s, and the JSON says all three surrounding vehicles yield to it: two approach from the west (one stopped 14~m from the intersection, one at 5~m/s and 23~m out) and one from the east at 7~m/s and 31~m out. MARCS places the vehicles on the west, west and east approaches, sets the vehicle behind the stopped car to zero speed (an assumption recorded in its log) and gives all three a yield-to-ego behavior. In CARLA, the two west vehicles stay in line, and the east vehicle stops at the intersection, waits for the ego to cross and drives on (Figure~\ref{fig:cmp-6a99}, bottom). The Baseline~B program places the 23~m vehicle on the east approach instead of the west, gives no vehicle a yield, and puts the ego 3~m before the intersection in the inside lane. The ego meets the two east vehicles in the intersection and collides with both, and it ends with a $75^{\circ}$ heading change, which fails the straight-maneuver check (top).

% ---------------------------------------------------------------
% 6 LIMITATIONS AND FUTURE WORK
% ---------------------------------------------------------------
\section{Limitations and Future Work}
Our annotation describes distances and speeds in words and omits some values, such as the lane or the exact starting distance, and MARCS fills these with logged defaults. We therefore place vehicles approximately as recorded. At the moment, MARCS covers four-way intersections with up to three surrounding vehicles and a fixed starting approach for the ego. Scenes in which the ego vehicle is already leaving the intersection or makes a U-turn fall outside this scope (Section~\ref{sec:overall} reports how many occur in our selection), and we do not model traffic lights and crosswalks.

The five agents use GPT~6 Luna, whose output can vary between runs. An LLM also wrote the input annotations from rule-based text, and a human evaluation judged about 92\% of them correct \citep{li2025womdreasoning}, so annotation errors carry into the scenarios we build. Structure checks reject malformed output and verification reports let us review each extraction, and we currently compare extracted values with the source text by hand. 

So, our most immediate next step is to combine the reasoning dataset with the real trajectory data of the same scenes from WOMD. This can be used to place vehicles exactly as recorded and compare a simulated run directly with the recorded one. We plan to extend the scenarios MARCS supports (traffic lights, crosswalks, U-turns, vehicles already leaving the intersection and more road layouts) and to run MARCS on more of the 5,246 candidate scenarios. To make the evaluation more systematic, we plan to fix the window in advance or set it from each clip's duration and to repeat runs over a larger set for tighter estimates. Finally, we plan to automate the comparison of extracted values with the source text, to feed simulator failures back into MARCS, and to automate the batch procedure.

% ---------------------------------------------------------------
% 7 CONCLUSION
% ---------------------------------------------------------------
\section{Conclusion}

We present a multi-agent reasoning pipeline for CARLA simulations (MARCS) to generate CARLA simulations of real driving scenarios described in the Waymo Open Motion Dataset (WOMD). Four LLM agents extract each scene into a fixed YAML template and leave a field empty when the annotation does not state it, a rule-based step converts the template into a specification and records every assumption, and GPT~6 Luna writes a Scenic program that uses a library of verified behaviors. Because the positions and speeds come from the annotation and from logged defaults, our simulated scenes follow the annotation and approximate the recorded scenes. In our comparisons, we find that MARCS generates CARLA simulations more reliably than the zero-shot and few-shot GPT-6.1 baselines. Further, we find that small errors can matter, and the agentic pipeline in MARCS can catch them by looking up lanes, placing the ego on an approach, and using verified CARLA behaviors from a library. Ultimately, MARCS is a step towards simulated scenarios that follow what happened on the road, and real trajectory data can make these reconstructed scenes more exact.

\section*{AI Use Statement}
The authors used several AI tools for assistance with computational implementations and manuscript editing. All AI assisted manuscript content was carefully reviewed and edited by the authors for accuracy and presentation. The authors take full responsibility for the content.

\clearpage
\onecolumn
\appendix
\hyphenpenalty=50 \exhyphenpenalty=50 \rightskip=0pt \leftskip=0pt

\section{Prompts Used for the Baselines}
\label{app:prompt}

\subsection*{Baseline A (zero-shot)}

Below is the prompt we gave the LLM for Baseline~A, together with the JSON file of one scenario. The model received no lane structure of the map and no behavior library. The map and model lines are the ones the generated files must contain, and \texttt{<YOUR\_PATH>} stands for the location of the map file on the machine that ran the simulator.

\begin{codebox}{plainprompt}{lst:baselineprompt}{Prompt 1: Prompt given to the LLM in Baseline A}
You convert a JSON traffic scene into a Scenic 2.1.0b4 program that runs
in CARLA 0.9.13.

INPUT: a JSON file of question-and-answer pairs describing one traffic
scene around a four-way intersection: the ego vehicle and the surrounding
agents, their positions relative to the ego, their speeds (m/s), their
intended maneuvers, and any interactions between them.

TASK: write one complete .scenic file that recreates the scene and runs
in CARLA. Output only the code, with no explanation.

ENVIRONMENT:
- Map and model lines, use exactly:
    param map = localPath('<YOUR_PATH>/Town05.xodr')
    param carla_map = 'Town05'
    model scenic.simulators.carla.model
- Use the blueprint 'vehicle.lincoln.mkz_2017' for every vehicle.
\end{codebox}

\subsection*{Baseline B (few-shot)}

Baseline~B uses the system prompt below, with the JSON file of one scenario as the user message. The four examples come from the example set of the MARCS Scenic agent, and \texttt{<YOUR\_PATH>} again stands for the location of the map file.

\begin{codebox}{promptsmall}{lst:fewshotprompt}{Prompt 2: System prompt given to the LLM in Baseline B}
You convert a JSON traffic scene into a Scenic 2.1.0b4 program that runs in CARLA 0.9.13.

INPUT: a JSON file of question-and-answer pairs describing one traffic scene around
a four-way intersection: the ego vehicle and the surrounding agents, their positions
relative to the ego, their speeds (m/s), their intended maneuvers, and any
interactions between them.

TASK: write one complete .scenic file that recreates the scene and runs in CARLA.
Output only the code, with no explanation.

ENVIRONMENT:
- Map and model lines, use exactly:
    param map = '<YOUR_PATH>/Town05.xodr'
    param carla_map = 'Town05'
    model scenic.simulators.carla.model
- Use the blueprint 'vehicle.lincoln.mkz_2017' for every vehicle.

EXAMPLES:
Below are four correct examples. Each one gives a short description of a scene and a
.scenic file for it that loads and runs in CARLA 0.9.13 on Town05, with the ego vehicle
completing its maneuver. Follow the structure and style of these files when you write
the file for the new scene.

### EXAMPLE 1

SCENE DESCRIPTION (YAML):
title: Ego drives straight through 4-way intersection (solo)
location:
 map: Town05
 site: PRIMARY_4WAY
agents:
 - id: ego
   spawn:
     approach: south
     lane: inside
     distance_from_intersection: 20
   initial_speed: 8
   target_speed: 8
   intent: straight
   vehicle_model: vehicle.lincoln.mkz_2017
interaction:
 - agent: ego
   behavior: follow_trajectory
termination:
 - distance_traveled: 50
 - time_elapsed: 30

OUTPUT (.scenic):
"""
Ego drives straight through 4-way intersection (solo)
"""

## MAP AND MODEL
param map = '<YOUR_PATH>/Town05.xodr'
param carla_map = 'Town05'
model scenic.simulators.carla.model

from scenic_lib.behaviors import *

## LOCATION
intersection = list(filter(lambda i: i.is4Way, network.intersections))[10]
ego_approach_lane = intersection.incomingLanes[0]

## TRAJECTORIES
ego_maneuver = Uniform(*filter(lambda m: m.type is ManeuverType.STRAIGHT,
                              ego_approach_lane.maneuvers))
ego_trajectory = [ego_approach_lane, ego_maneuver.connectingLane, ego_maneuver.endLane]

## SPAWN POINTS
ego_spawn = OrientedPoint following roadDirection from ego_approach_lane.centerline[-1] for -20

## SCENARIO
EGO_TARGET_SPEED = 8

ego = Car at ego_spawn,
   with blueprint 'vehicle.lincoln.mkz_2017',
   with behavior FollowTrajectory(ego_trajectory, EGO_TARGET_SPEED)

## TERMINATION
terminate when (distance from ego to ego_spawn) > 50
terminate after 30 seconds

### EXAMPLE 2

SCENE DESCRIPTION (YAML):
title: Yield to vehicle approaching from right
location:
 map: Town05
 site: PRIMARY_4WAY
agents:
 - id: ego
   spawn:
     approach: south
     lane: inside
     distance_from_intersection: 10
   initial_speed: 8
   target_speed: 8
   intent: straight
   vehicle_model: vehicle.lincoln.mkz_2017
 - id: adversary1
   spawn:
     approach: east
     lane: inside
     distance_from_intersection: 15
   initial_speed: 8
   target_speed: 8
   intent: straight
   vehicle_model: vehicle.lincoln.mkz_2017
interaction:
 - agent: ego
   behavior: yield_to adversary1
 - agent: adversary1
   behavior: follow_trajectory
termination:
 - distance_traveled: 30
 - time_elapsed: 30

OUTPUT (.scenic):
"""
Yield to vehicle approaching from right
"""

## MAP AND MODEL
param map = '<YOUR_PATH>/Town05.xodr'
param carla_map = 'Town05'
model scenic.simulators.carla.model

from scenic_lib.behaviors import *

## LOCATION
intersection = list(filter(lambda i: i.is4Way, network.intersections))[10]
ego_approach_lane = intersection.incomingLanes[0]
adversary1_approach_lane = intersection.incomingLanes[2]

## TRAJECTORIES
ego_maneuver = Uniform(*filter(lambda m: m.type is ManeuverType.STRAIGHT,
                              ego_approach_lane.maneuvers))
ego_trajectory = [ego_approach_lane, ego_maneuver.connectingLane, ego_maneuver.endLane]

adversary1_maneuver = Uniform(*filter(lambda m: m.type is ManeuverType.STRAIGHT,
                                     adversary1_approach_lane.maneuvers))
adversary1_trajectory = [adversary1_approach_lane, adversary1_maneuver.connectingLane, adversary1_maneuver.endLane]

## SPAWN POINTS
ego_spawn = OrientedPoint following roadDirection from ego_approach_lane.centerline[-1] for -10
adversary1_spawn = OrientedPoint following roadDirection from adversary1_approach_lane.centerline[-1] for -15

## SCENARIO
EGO_TARGET_SPEED = 8
ADVERSARY1_TARGET_SPEED = 8
ADVERSARY1_DISTANCE = 15

adversary1 = Car at adversary1_spawn,
   with blueprint 'vehicle.lincoln.mkz_2017',
   with behavior FollowTrajectory(adversary1_trajectory, ADVERSARY1_TARGET_SPEED)

ego = Car at ego_spawn,
   with blueprint 'vehicle.lincoln.mkz_2017',
   with behavior YieldTo(ego_trajectory, EGO_TARGET_SPEED, adversary1, adversary1_spawn, ADVERSARY1_DISTANCE, intersection)

## TERMINATION
terminate when (distance from ego to ego_spawn) > 30
terminate after 30 seconds

### EXAMPLE 3

SCENE DESCRIPTION (YAML):
title: Oncoming vehicle turns left across path (ego avoids collision)
location:
 map: Town05
 site: PRIMARY_4WAY
agents:
 - id: ego
   spawn:
     approach: south
     lane: inside
     distance_from_intersection: 25
   initial_speed: 10
   target_speed: 10
   intent: straight
   vehicle_model: vehicle.lincoln.mkz_2017
 - id: adversary1
   spawn:
     approach: north
     lane: inside
     distance_from_intersection: 15
   initial_speed: 8
   target_speed: 8
   intent: left_turn
   vehicle_model: vehicle.lincoln.mkz_2017
interaction:
 - agent: ego
   behavior: brake_when_distance_to adversary1 <= 15
 - agent: adversary1
   behavior: follow_trajectory
termination:
 - distance_traveled: 50
 - time_elapsed: 30

OUTPUT (.scenic):
"""
Oncoming vehicle turns left across path (ego avoids collision)
"""

## MAP AND MODEL
param map = '<YOUR_PATH>/Town05.xodr'
param carla_map = 'Town05'
model scenic.simulators.carla.model

from scenic_lib.behaviors import *

## LOCATION
intersection = list(filter(lambda i: i.is4Way, network.intersections))[10]
ego_approach_lane = intersection.incomingLanes[0]
adversary1_approach_lane = intersection.incomingLanes[4]

## TRAJECTORIES
ego_maneuver = Uniform(*filter(lambda m: m.type is ManeuverType.STRAIGHT,
                              ego_approach_lane.maneuvers))
ego_trajectory = [ego_approach_lane, ego_maneuver.connectingLane, ego_maneuver.endLane]

adversary1_maneuver = Uniform(*filter(lambda m: m.type is ManeuverType.LEFT_TURN,
                                     adversary1_approach_lane.maneuvers))
adversary1_trajectory = [adversary1_approach_lane, adversary1_maneuver.connectingLane, adversary1_maneuver.endLane]

## SPAWN POINTS
ego_spawn = OrientedPoint following roadDirection from ego_approach_lane.centerline[-1] for -25
adversary1_spawn = OrientedPoint following roadDirection from adversary1_approach_lane.centerline[-1] for -15

## SCENARIO
EGO_TARGET_SPEED = 10
ADVERSARY1_TARGET_SPEED = 8
BRAKE_THRESHOLD = 15

adversary1 = Car at adversary1_spawn,
   with blueprint 'vehicle.lincoln.mkz_2017',
   with behavior FollowTrajectory(adversary1_trajectory, ADVERSARY1_TARGET_SPEED)

ego = Car at ego_spawn,
   with blueprint 'vehicle.lincoln.mkz_2017',
   with behavior BrakeWhenClose(ego_trajectory, EGO_TARGET_SPEED, adversary1, BRAKE_THRESHOLD)

## TERMINATION
terminate when (distance from ego to ego_spawn) > 50
terminate after 30 seconds

### EXAMPLE 4

SCENE DESCRIPTION (YAML):
title: Ego turns right at 4-way intersection (solo)
location:
 map: Town05
 site: PRIMARY_4WAY
agents:
 - id: ego
   spawn:
     approach: south
     lane: outside
     distance_from_intersection: 15
   initial_speed: 8
   target_speed: 8
   intent: right_turn
   vehicle_model: vehicle.lincoln.mkz_2017
interaction:
 - agent: ego
   behavior: follow_trajectory
termination:
 - distance_traveled: 30
 - time_elapsed: 30

OUTPUT (.scenic):
"""
Ego turns right at 4-way intersection (solo)
"""

## MAP AND MODEL
param map = '<YOUR_PATH>/Town05.xodr'
param carla_map = 'Town05'
model scenic.simulators.carla.model

from scenic_lib.behaviors import *

## LOCATION
intersection = list(filter(lambda i: i.is4Way, network.intersections))[10]
ego_approach_lane = intersection.incomingLanes[1]

## TRAJECTORIES
ego_maneuver = Uniform(*filter(lambda m: m.type is ManeuverType.RIGHT_TURN,
                              ego_approach_lane.maneuvers))
ego_trajectory = [ego_approach_lane, ego_maneuver.connectingLane, ego_maneuver.endLane]

## SPAWN POINTS
ego_spawn = OrientedPoint following roadDirection from ego_approach_lane.centerline[-1] for -15

## SCENARIO
EGO_TARGET_SPEED = 8

ego = Car at ego_spawn,
   with blueprint 'vehicle.lincoln.mkz_2017',
   with behavior FollowTrajectory(ego_trajectory, EGO_TARGET_SPEED)

## TERMINATION
terminate when (distance from ego to ego_spawn) > 30
terminate after 30 seconds

NOW CONVERT THE SCENE THAT FOLLOWS.
The next message contains the JSON for the new scene. Output only the complete .scenic file.
\end{codebox}

\section{Agent Guide Files}
\label{app:skills}

Each extraction agent follows a \texttt{SKILL.md} file of questions to ask of the annotation, grouped by topic (Section~3.1.3). We reproduce all four files in full.

\subsection*{Agent 1: environment}
\begin{lstlisting}[style=plainprompt,frame=single,basicstyle=\ttfamily\scriptsize]
# Agent 1 -- Environment

## Intersection

- What type of intersection is described in the environment Q&A?
- How many lanes are described?
- What road or lane characteristics are explicitly mentioned?
- What is the ego vehicle's position relative to the intersection?
- Are any distances or directions relative to the intersection center provided?

## Traffic Controls

- Are traffic lights present?
- What traffic light state is described?
- Is a traffic light's distance from the ego vehicle specified?
- Are stop signs present?
- Which traffic controls are explicitly mentioned in the environment Q&A?

## Road Features

- Are crosswalks present?
- Are speed bumps present?
- Where are these features located relative to the ego vehicle?
- What distances to these features are explicitly provided?

## Evidence and Consistency

- Which environmental details are directly supported by the environment Q&A?
- Which environmental details are not specified?
- Are any environmental answers inconsistent with one another?
\end{lstlisting}

\subsection*{Agent 2: ego vehicle}
\begin{lstlisting}[style=plainprompt,frame=single,basicstyle=\ttfamily\scriptsize]
# Agent 2 -- Ego

## Ego Identity and Motion

- What is the ego vehicle's ID in the existing scenario metadata?
- What speed is explicitly stated in the ego Q&A?
- Is the ego vehicle stationary, accelerating, decelerating, or moving at a constant speed?
- What maneuver is the ego vehicle performing?
- Is the ego vehicle moving straight, turning left, turning right, or performing another maneuver?

## Lane and Intersection Position

- Which lane is the ego vehicle occupying?
- Is the ego vehicle approaching, entering, inside, or exiting the intersection?
- What distances or directions relative to the intersection are explicitly provided?
- Which direction is each offset stated in? Record front, behind, left and right exactly as the answer states them. If the answer says "the intersection center is 20.0 meters in front of the ego agent and 10.0 meters on the left", then front_m is 20 and left_m is 10. Never swap front with behind or left with right.
- How does the ego vehicle's described position relate to the environment information already extracted?

## Heading and Traffic Controls

- What heading or direction is explicitly described?
- Is the ego vehicle approaching or responding to a traffic light?
- Is the ego vehicle approaching or responding to a stop sign?
- Is the ego vehicle approaching a crosswalk or speed bump?
- Which distances to traffic controls or road features are explicitly supported by the ego Q&A?

## Future Action

- Does the ego Q&A explicitly describe an intended or future action?
- What future action, if any, is directly supported by the ego Q&A?

## Evidence and Consistency

- Which ego attributes are directly supported by the ego Q&A?
- Which ego attributes are not specified?
- Does the ego vehicle's motion agree with its described maneuver?
- Are the ego vehicle's position and motion consistent with the existing environment information?
- Do any differences between the ego Q&A and environment information represent a contradiction or different descriptions of the same situation?
\end{lstlisting}

\subsection*{Agent 3: surrounding vehicles}
\begin{lstlisting}[style=plainprompt,frame=single,basicstyle=\ttfamily\scriptsize]
# Agent 3 -- Surrounding Agents

## Agent Identification

- Which surrounding-agent numbers are explicitly referenced in the surrounding Q&A?
- What type of road user is each surrounding agent?
- Which surrounding-agent ID corresponds to each referenced agent number in the scenario metadata?
- Is any referenced surrounding agent actually the ego vehicle?

## Motion and Maneuver

- What speed is explicitly provided for each surrounding agent?
- Is each surrounding agent stationary, accelerating, decelerating, or moving at a constant speed?
- What maneuver is each surrounding agent performing?
- Which motion or maneuver attributes are not specified?

## Lane Information

- What lane is each surrounding agent occupying?
- Is a lane index explicitly provided?
- Is each surrounding agent in the same lane as the ego vehicle or a different lane?
- What lane relationships are directly supported by the surrounding Q&A?

## Position Relative to Ego

- Is each surrounding agent in front of, behind, left of, or right of the ego vehicle?
- What distances in meters are explicitly provided?
- Are multiple directional offsets given for the same surrounding agent?
- Are the positions consistent with the ego information already extracted?

## Position Relative to Intersection

- Where is each surrounding agent located relative to the intersection?
- Is each agent approaching, entering, inside, or exiting the intersection?
- Is a distance from the intersection center explicitly provided?
- Is each agent on the same side of the intersection as the ego vehicle or another side?
- If an agent is described as on the left or on the right of the intersection, record it as the left or right side of the intersection (left_of_intersection or right_of_intersection).
- How does each agent's position relate to the previously extracted environment?

## Heading

- What heading is described for each surrounding agent?
- Is the heading relative to the ego vehicle or the intersection?
- Which heading relationships are explicitly supported by the surrounding Q&A?

## Traffic Controls and Road Features

- Are any traffic lights, stop signs, crosswalks, or speed bumps described for each surrounding agent?
- Are their states, positions, or distances explicitly provided?
- Which details are specific to a surrounding agent rather than only to the general environment?

## Evidence and Consistency

- Which attributes are directly supported by the surrounding Q&A?
- Which attributes are not specified?
- Are any surrounding-agent descriptions inconsistent with one another?
- Are the surrounding agents' positions and movements consistent with the existing ego and environment information?
- Can each extracted fact be associated with the correct surrounding-agent number?
\end{lstlisting}

\subsection*{Agent 4: interactions and behaviors}
\begin{lstlisting}[style=plainprompt,frame=single,basicstyle=\ttfamily\scriptsize]
# Agent 4 -- Interactions and Behaviors

## Interaction Identification

- Which interactions between the ego vehicle and surrounding agents are explicitly described in the interaction Q&A?
- Which surrounding-agent numbers are referenced?
- Which actual vehicle IDs correspond to those agent numbers?
- Does each referenced vehicle exist in the previously extracted surrounding-agent information?
- Does the interaction Q&A explicitly indicate that no interaction will occur for any agent?

## Interaction Type

- Is the interaction described as yielding, following, crossing, merging, or another relationship?
- Which vehicle is yielding, if any?
- Which vehicle has priority? If one vehicle yields to another, the vehicle it yields to has priority.
- Which actual vehicle IDs fill yielding_agent and priority_agent? Both must be filled for a yield (the ego's ID is scenario.ego_id), with IDs and never text such as "surrounding_agent_0".
- Is a leader-follower relationship described?
- Which agent is the leader and which is the follower?
- Is collision risk explicitly described?
- Does the interaction type agree with the described movements of the vehicles?

## Ego and Surrounding Actions

- What action is the ego vehicle expected to take?
- What action is each surrounding agent expected to take?
- Are the actions explicitly described in the interaction Q&A?
- Are the actions consistent with the ego vehicle's current motion and maneuver?
- Are the actions consistent with the surrounding agents' positions and motion?
- How do the intersection layout and road features relate to the anticipated actions?

## Ego Behavior

- What future behavior is explicitly described for the ego vehicle?
- Does the interaction Q&A indicate that the ego will continue, slow down, stop, yield, turn, or follow another vehicle?
- Which previously extracted environmental and ego attributes support that behavior?
- Which behavior parameters are explicitly supported by the available information?

## Surrounding-Agent Behaviors

- What future behavior is described for each surrounding agent?
- Is a surrounding agent expected to yield, proceed, stop, follow, or avoid interaction?
- Does the interaction Q&A provide enough information to identify a behavior?
- Which behavior parameters are explicitly supported?
- Is a behavior actually described, or is only the absence of interaction stated?

## Cross-Agent Consistency

- How do the environment, ego, and surrounding-agent information explain each interaction?
- Are the anticipated interactions consistent with the relative positions of the vehicles?
- Are the anticipated interactions consistent with their speeds, motions, and maneuvers?
- Does any predicted behavior contradict previously extracted information?
- Does a stationary vehicle necessarily imply yielding, or is yielding explicitly described?
- Are any interactions or behaviors being inferred without sufficient evidence?

## Evidence and Missing Information

- Which interaction details are directly supported by the interaction Q&A?
- Which details are supported by previously extracted YAML sections?
- Which details are not specified?
- Are any behavior names or parameters unsupported by the available evidence?
- Are all referenced vehicle IDs consistent with the scenario metadata?
\end{lstlisting}

\section{Rationale for the Default Values}
\label{app:defaults}

We use the constants in Table~\ref{tab:constants} only when the annotation is silent, and we write every use into the specification's description. We checked each value against the 50 selected scenarios. These are the same scenarios we evaluate on, so this serves as a consistency check, and Table~\ref{tab:defaults-evidence} summarizes the evidence for each value.

\begin{table}[H]
\centering
\small
\rowcolors{2}{white}{tabband}
\begin{tabular}{@{}>{\raggedright\arraybackslash}p{0.2\columnwidth}>{\raggedright\arraybackslash}p{0.45\columnwidth}>{\raggedright\arraybackslash}p{0.25\columnwidth}@{}}
\toprule
\rowcolor{tabhead}\hd{Constant} & \hd{Evidence in the data} & \hd{Use in the 46 scenarios}\\
\midrule
Default speed, 8~m/s & Median speed of the 129 moving vehicles is 8~m/s (quartiles 3 and 12) & Never needed\\
Default distance, 15~m & Ego distance stated in 12 scenarios, median 12.7~m (range 4--25); surrounding median 22~m & Ego: 34 times; surrounding: once\\
Distance limits, 4~m and 45~m & Stated surrounding distances 7--61~m, and 44 of 48 are 45~m or less & Changed five start positions\\
Minimum gap, 8~m & Vehicle length 4.9~m leaves 3.1~m of clear space & Moved a vehicle 15 times\\
Stop buffer, 2~m; queue gap, 8~m & Library default; queue gap equals the minimum gap & Applied to queued yielding vehicles\\
\bottomrule
\end{tabular}
\caption{Evidence for each default value.}
\label{tab:defaults-evidence}
\end{table}

\textbf{Default speed (8~m/s).} Across the 50 scenarios the annotations state a speed for 146 vehicles (the ego and every surrounding vehicle). Of these, 129 move at 1~m/s or faster, and their median speed is 8~m/s, with quartiles at 3 and 12~m/s and a range of 1 to 21~m/s. We therefore use the median speed of a moving vehicle in our data as the default. Every vehicle's speed was stated in the 46 converted scenarios, so the default serves as a fallback for scenes outside this set.

\textbf{Default distance (15~m).} The annotation states the ego's distance to the intersection, or lets us derive it from the intersection-center numbers, in only 12 of the 46 scenarios, and we use the default in the other 34. In those 12 scenarios the median distance is 12.7~m (range 4 to 25~m), and the 48 surrounding vehicles that state a distance have a median of 22~m. A default of 15~m places the ego on the approach, short of the intersection and inside the range we see for the ego in the data. We used it for a surrounding vehicle only once.

\textbf{Distance limits (4~m and 45~m).} Stated distances of surrounding vehicles range from 7 to 61~m, and 44 of the 48 are 45~m or less. The limits changed a start position in five cases (a distance clamped to 45~m three times and to 4~m twice), and we log each change.

\textbf{Spacing (8~m).} We model vehicles as 4.9~m long (Section~3.2.5), so a minimum gap of 8~m leaves 3.1~m of clear space between two vehicles in the same lane and prevents overlap at the start. The spacing rule moved a vehicle 15 times, and we log each move. The queue gap uses the same 8~m so that queued vehicles stop one spacing apart.

\textbf{Stop buffer (2~m).} A yielding vehicle stops 2~m before the intersection boundary, which is the default of the behavior library. A queued vehicle stops a further 8~m back for each moving yielding vehicle ahead of it, so that each vehicle has its own stopping spot.

\textbf{Evidence that the defaults work.} In the 34 scenarios that use the default ego distance, the ego completed its specified maneuver in all 34 under the long window, and no collision occurred in the intersection window. The same holds for the 12 scenarios with a stated distance. The two collisions under the long window occurred one in each group, so they do not point to the default distance. We did not vary the defaults, so these results show that the chosen values caused no failures in these scenarios and leave the comparison with other values to future work.

\clearpage
\section{JSON for the Left Turn Scenario}
\label{app:scenario-json}

The full WOMD-Reasoning JSON annotation for the scenario in Figure~\ref{fig:baseline-frames} is reproduced below.

\begin{lstlisting}[style=plainprompt,frame=single,basicstyle=\ttfamily\footnotesize]
{
 "sid": "1e066d1c7bb80349",
 "ego": 8641,
 "cur_time": 1.0,
 "future_time": 3.0,
 "rel_id": [
  3757,
  8641
 ],
 "rel_qa_id": [
  0,
  1
 ],
 "env_q": [
  "Can you describe the type of intersection present in the current driving scenario?",
  "Where is the intersection located relative to the ego agent?",
  "Is there a crosswalk in the vicinity of the ego agent?",
  "What is the status of the traffic light for the ego agent at this moment?",
  "Is there any indication of a stop sign affecting the ego agent?",
  "Does the scenario mention the presence of speed bumps?"
 ],
 "env_a": [
  "The intersection is a 4 way intersection.",
  "The intersection center is 2.0 meters on the right and 2.0 meters in front of the ego agent.",
  "Yes, the ego agent is approaching a crosswalk 3 meters ahead.",
  "The traffic light for the ego agent is green.",
  "No, there is no mention of a stop sign affecting the ego agent.",
  "No, speed bumps are not mentioned in the scenario."
 ],
 "ego_q": [
  "What is the ego agent's current speed?",
  "What is the ego agent's motion status?",
  "Can you specify the ego agent's current position in the intersection?",
  "What maneuver is the ego agent currently performing?",
  "How is the traffic light influencing the ego agent's behavior?",
  "Is there a crosswalk that the ego agent is approaching?"
 ],
 "ego_a": [
  "The ego agent's current speed is 6 m/s.",
  "The ego agent is accelerating.",
  "The ego agent is in the intersection.",
  "The ego agent is turning left.",
  "The traffic light is green, allowing the ego agent to proceed.",
  "Yes, the ego agent is approaching a crosswalk 3 meters ahead."
 ],
 "sur_q": [
  "What type of agent is surrounding agent #0?",
  "What is the current speed of surrounding agent #0?",
  "What is the motion status of surrounding agent #0?",
  "Where is surrounding agent #0 located in relation to the ego agent?",
  "How far is surrounding agent #0 from the intersection center?",
  "What is the direction of travel for surrounding agent #0 relative to the ego agent?",
  "Is surrounding agent #0 approaching any traffic control devices?",
  "Does the input mention a traffic light affecting surrounding agent #0?",
  "Is there any information about a stop sign for surrounding agent #0?",
  "Is there any mention of a speed bump for surrounding agent #0?"
 ],
 "sur_a": [
  "Surrounding agent #0 is a vehicle.",
  "The current speed of surrounding agent #0 is 6 m/s.",
  "Surrounding agent #0 is decelerating.",
  "Surrounding agent #0 is 19 meters in front of the ego agent and 6 meters on the left.",
  "Surrounding agent #0 is 19 meters away from the intersection center.",
  "Surrounding agent #0 is heading the opposite direction as the ego agent.",
  "Yes, surrounding agent #0 is approaching a crosswalk 2 meters ahead.",
  "No, there is no mention of a traffic light affecting surrounding agent #0.",
  "No, there is no mention of a stop sign for surrounding agent #0.",
  "No, there is no mention of a speed bump for surrounding agent #0."
 ],
 "int_q": [
  "What interactions are anticipated between the ego agent and surrounding agent #0 as they navigate the intersection?",
  "What is the ego agent planning to do shortly?"
 ],
 "int_a": [
  "The ego agent will yield to surrounding agent #0 because they are both in the intersection and the ego agent is turning left while surrounding agent #0 is on the left side of the ego agent, indicating that the ego agent must give way.",
  "The ego agent intends to complete its left turn and exit the intersection. It will yield to surrounding agent #0 who is on the left side and also in the intersection. The green traffic light allows the ego agent to proceed, but caution is required due to the presence of surrounding agent #0."
 ]
}
\end{lstlisting}

% ---------------------------------------------------------------
% WORKS CITED  (Poddubnyy and Safa entries checked against arXiv)
% ---------------------------------------------------------------
\clearpage
\onecolumn
\hyphenpenalty=10000\exhyphenpenalty=10000\raggedright
\bibliographystyle{plainnat}
\bibliography{references}

\end{document}